\RequirePackage[dvipsnames,svgnames,table]{xcolor}
\documentclass[11pt,letterpaper]{template/style}

\usepackage[numbers,sort&compress]{natbib}
\setcitestyle{square}
\usepackage{xspace}
\usepackage{subcaption}
\usepackage{multirow}
\usepackage{makecell}
\usepackage{adjustbox}
\usepackage{wrapfig}
\usepackage{cuted}
\usepackage{currfile}
\newcommand{\cmark}{\ding{51}}
\newcommand{\xmark}{\ding{55}}
\newcommand{\tmark}{$\triangle$}

\makeatletter
\DeclareRobustCommand\onedot{\futurelet\@let@token\@onedot}
\def\@onedot{\ifx\@let@token.\else.\null\fi\xspace}
\def\eg{\emph{e.g}\onedot} 
\def\ie{\emph{i.e}\onedot} 

\makeatother

\usepackage{fvextra}
\definecolor{pmain}{HTML}{2E7D5B}
\definecolor{pback}{HTML}{F3F9F6}
\newtcolorbox[auto counter]{promptbox}[2][]{
  breakable, enhanced, frame hidden, sharp corners,
  colback=pback, borderline west={2.5pt}{0pt}{pmain},
  coltitle=pmain, fonttitle=\bfseries\small,
  title={Prompt~\thetcbcounter: #2}, attach title to upper, after title={\par\vspace{2pt}},
  left=8pt, right=5pt, top=5pt, bottom=5pt, #1
}

\def\papername{FIRST: Faithful, Interactive, Realistic, Simulation-ready Twins}
\def\algoname{FIRST}

\title{FIRST: Faithful, Interactive, Realistic,\\ Simulation-ready Twins}
\runningtitle{\papername}

\hypersetup{pdftitle={\papername},pdfauthor={Gyeongrak Choe, Yeonsoo Park, Jeonghwa Heo, Jonguk Cheon, H. Jin Kim, Youngseok Jang}}

\newcommand{\affmark}[1]{\textsuperscript{\textcolor{BgPrimary600}{\textbf{#1}}}}

\author{Gyeongrak Choe\affmark{1,*}, Yeonsoo Park\affmark{1,*}, Jeonghwa Heo\affmark{1}, Jonguk Cheon\affmark{1}, H. Jin Kim\affmark{1}, Youngseok Jang\affmark{2,\textdagger}\\
\affmark{1}Seoul National University\quad
\affmark{2}Korea Advanced Institute of Science \& Technology\\
{\footnotesize\affmark{*}Equal contribution\quad\affmark{\textdagger}Project lead and corresponding author}
}

\begin{document}

\begin{abstract}
\section*{Abstract}
Interactive digital twins must remain faithful to the captured world, even under physics and object rearrangement.
Yet existing methods alter the observed geometry and appearance, leave objects incomplete, or produce physically unstable scenes.
We present FIRST, a framework that reconstructs faithful, photorealistic, and simulation-ready indoor digital twins from a single RGB video.
Our key idea is to preserve observed surfaces while completing unseen regions consistently with their surroundings.
We reconstruct instance-level meshes and Gaussian splats, and build a Structure Graph encoding physical relations between objects.
Generative priors complete the unseen geometry, which we refine under observation, contact, and support constraints to obtain complete, physically stable objects.
We then jointly fit mesh-anchored Gaussians to real images and geometry-grounded synthesized views, extending the observed appearance consistently to unseen surfaces.
On ScanNet++ and Seasoned Place, FIRST outperforms state-of-the-art baselines in instance matching recall and rendering quality while preserving reconstruction fidelity after physics simulation.
Object rearrangement tests on Seasoned Place further validate the geometry and appearance of newly revealed surfaces.
Project~page: \url{https://first-real2sim.github.io}
\end{abstract}

\maketitle

\begin{center}
\centering
\includegraphics[width=0.88\linewidth]{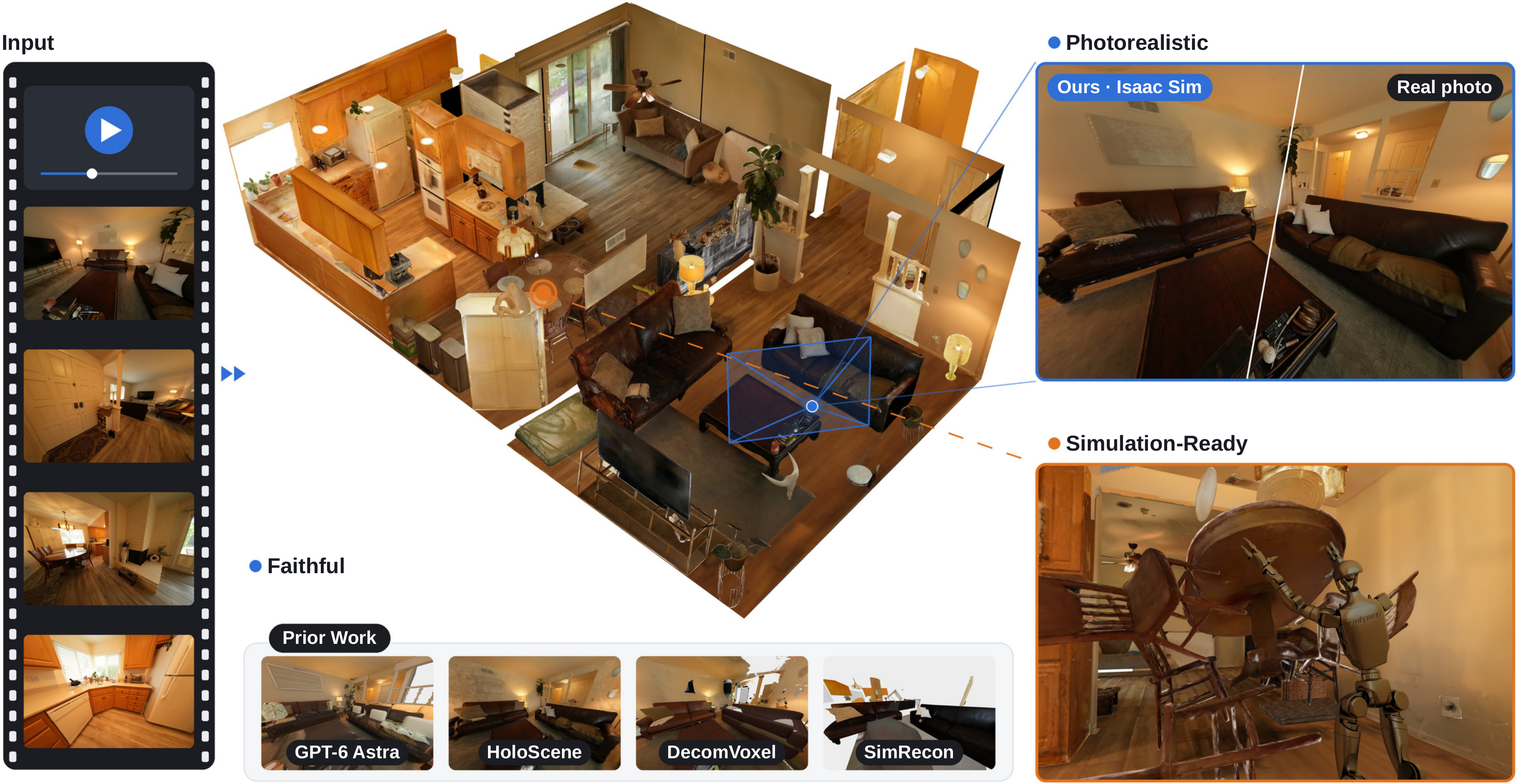}
\captionsetup{hypcap=false}
\captionof{figure}{\textbf{\algoname{} reconstructs a faithful, photorealistic, and simulation-ready digital twin from a single casual video.} The twin of the entire house stays faithful to every observed surface (center), renders like the real photo inside Isaac Sim (top right), and consists of complete objects that a humanoid robot can physically interact with (bottom right). Prior real-to-sim methods, rendered from the same view, miss or distort the observed content (bottom).}
\captionsetup{hypcap=true}
\label{fig:\currfilebase}%
\end{center}

\begin{table}[!t]
\centering
\renewcommand{\arraystretch}{0.9}
\footnotesize
\setlength{\tabcolsep}{2.5pt}
\caption{Qualitative comparison of real-to-sim methods.
Faithful: fidelity to the observed geometry and appearance.
\cmark: strong; \tmark: partial; \xmark: limited.
Bold baselines are rated using our experiments;
other entries summarize the papers.}
\label{tab:relwork_comparison}
\begin{tabular*}{\linewidth}{@{\extracolsep{\fill}}lccccc}
\toprule
 & \multicolumn{2}{c}{Faithful}
 & & \multicolumn{2}{c}{Sim-ready} \\
\cmidrule(lr){2-3} \cmidrule(lr){5-6}
Method & Geometry & Appearance & Photorealism & Object completeness & Physical stability \\
\midrule
\multicolumn{6}{l}{\textit{Reconstruction-based}} \\
\textbf{HoloScene}~\citep{xia2025holoscene}
 & \tmark & \cmark & \cmark & \tmark & \xmark \\
\textbf{DecomVoxel}~\citep{ni2026decomvoxel}
 & \tmark & \tmark & \tmark & \cmark & \xmark \\
\midrule
\multicolumn{6}{l}{\textit{Generation-based}} \\
\textbf{SimRecon}~\citep{xia2026simrecon}
 & \xmark & \xmark & \xmark & \cmark & \xmark \\
ReplicateAnyScene~\citep{dong2026replicateanyscene}
 & \tmark & \tmark & \tmark & \cmark & \tmark \\
\midrule
\multicolumn{6}{l}{\textit{Retrieval- / Agent-based}} \\
LiteReality~\citep{huang2025litereality}
 & \tmark & \tmark & \tmark & \cmark & \tmark \\
\textbf{Astra}~\citep{openai2026gpt6astra}
 & \tmark & \tmark & \tmark & \cmark & \cmark \\
\midrule
\textbf{{\algoname} (Ours)}
 & \cmark & \cmark & \cmark & \cmark & \cmark \\
\bottomrule
\end{tabular*}
\par\vspace{3pt}
\begin{minipage}{\linewidth}
\scriptsize
\tmark{} in each column ---
\textit{Geometry}: the seen geometry is generated or authored and only loosely aligned to the capture.
\textit{Appearance}: textures are generated from, projected from, or optimized against the captured images.
\textit{Photorealism}: textured meshes fitted to the captured images.
\textit{Object completeness}: objects are separated, but unseen parts are completed only with 2D priors or not at all.
\textit{Physical stability}: objects are only settled by simulation or adjusted by simple rules.
\end{minipage}
\end{table}

\section{Introduction}
\label{sec:intro}

A digital twin of the real world is meant to be acted in, not just looked at.
Applications from VR/XR~\citep{jiang2024vrgs} and gaming~\citep{xia2024video2game} to embodied AI~\citep{jain2026polaris,jia2026gsplayground,dai2024acdc} need to pick up, move, and collide with the objects inside it.
Reconstructions from video now look the same as reality along the captured path~\citep{mildenhall2020nerf,kerbl20233dgs,liu2025deformablebeta,ye2026dpges}. However, this realism does not hold once the scene is interacted with. Lifting an object reveals a missing back or a visibly synthetic one, and enabling physics makes objects fall, roll, and fly apart.

To serve as an interactive digital twin, a real-to-sim scene must have three properties at once.
(1) Faithful: the geometry and appearance of everything the camera observed match the captured space.
(2) Photorealistic: renderings look like photographs, including the surfaces revealed when objects are moved.
(3) Simulation-ready: the scene consists of complete, separate objects that remain stable under physics.
In everyday scenes crowded with objects, a casual capture observes only part of each object, so the seen part must remain faithful to the observation while the unseen part must be completed plausibly.
Neither is straightforward.
For the seen part, the observation of an object is mixed with its neighbors, and a generated object does not match it by itself.
For the unseen part, the generated geometry does not fit its neighbors, which moves the seen part out of place in simulation, and the generated appearance differs from the captured one.

No existing method achieves all three properties together (Table~\ref{tab:relwork_comparison}).
Reconstruction-based methods~\citep{ni2024phyrecon,ni2025dprecon,xia2025holoscene,yang2025instascene,ni2026decomvoxel} preserve the seen part but struggle to complete the unseen part.
Generation-based methods~\citep{xia2026simrecon,dong2026replicateanyscene,xu2026rescene,xia2026fire3d,qin2026lucida}, in contrast, produce complete objects but align each one to the capture only in pose and scale, leaving its shape as generated even where it disagrees with the observation.
Additional physical correction only repositions the objects, which moves the objects even further from where they were observed.
Retrieval-based~\citep{dai2024acdc,deitke2023phone2proc,yu2025metascenes,huang2025litereality} and agent-based methods~\citep{openai2026gpt6astra,lin2026grase,xie2026codimrecon,huang2026literealityagent} build scenes from retrieved or authored assets, resembling the captured space rather than reconstructing it.

We propose {\algoname}, a real-to-sim framework that reconstructs faithful, photorealistic, and simulation-ready scenes from a single video. Unlike prior methods, it completes each object, keeping its seen part faithful to the observation and its unseen part plausible and physically stable.
We first decompose the reconstructed scene into a semantic mesh of separate objects and a Structure Graph of their physical relations.
For the seen part, we isolate each object by removing its occluders across multiple views, and generate a complete mesh from these clean views that is aligned to the observed surface. For the unseen part, we deform the mesh to fit its neighbors according to the Structure Graph, while preserving the seen part and the mesh topology. Finally, we fit mesh-constrained 3DGS to each object for a photorealistic appearance, synthesizing the unseen part to be consistent with the seen part.
On ScanNet++~\citep{yeshwanth2023scannetpp} and Seasoned Place~\citep{anonymous2026seasoned}, our method outperforms existing methods in fidelity to the observation and stability after simulation. On Seasoned Place, which includes the scene after objects are moved, it also produces more photorealistic newly revealed surfaces.

Our main contributions are as follows:
\begin{itemize}
    \item We present FIRST, a framework that reconstructs faithful, photorealistic, and simulation-ready indoor digital twins composed of complete objects from a single RGB video.

    \item We complete object meshes to be faithful to observations, plausible in unseen regions, and physically stable. We achieve this through observation-guided fitting and geometric refinement under the contact and support constraints of a Structure Graph.

    \item We reconstruct photorealistic appearance consistent across seen and unseen parts. We jointly fit mesh-anchored Gaussians to real observations and synthesized views grounded in completed geometry.

    \item FIRST achieves state-of-the-art reconstruction fidelity on ScanNet++ and Seasoned Place, maintaining this fidelity even after physics simulation. We further validate completion quality through object rearrangement tests on Seasoned Place.
\end{itemize}

\section{Related Work}
\label{sec:relwork}

\subsection{Photorealistic Scene Representation}
Gaussian splatting reconstructs captured scenes with renderings nearly indistinguishable from photographs~\citep{kerbl20233dgs,huang20242dgs,liu2025deformablebeta,ye2026dpges,held2026meshsplatting}, and the splats can be rendered directly inside robot simulators~\citep{wu20253dgut,jia2026gsplayground,jain2026polaris,jiang2025gsworld,qureshi2025splatsim}.
However, the scene remains a single piece, or its objects are scanned or generated separately and inserted~\citep{jain2026polaris,jia2026gsplayground,gao2026mirage2matter,qureshi2025splatsim}.
Objects segmented out of a splatted scene~\citep{ye2024gaussiangrouping,wang2025decoupledgaussian,kamal2026objectsplat} are empty where the camera never looked.
Building on these high-fidelity reconstructions, we produce complete, per-object simulation assets.

\subsection{Real-to-Sim Scene Reconstruction}
Real-to-sim scene reconstruction converts a real-world capture into a simulation-ready scene where each object is a separate, complete asset.
Existing methods differ in how they obtain each object (Table~\ref{tab:relwork_comparison}). \\
\textbf{Reconstruction-based} methods recover each object by optimizing it against the input images, which keeps the seen part faithful but leaves the unseen part to priors.
Early approaches constrain it with physical or structural regularizers~\citep{ni2024phyrecon,xia2025drawer} or with 2D diffusion priors~\citep{ni2025dprecon,xia2025holoscene}, but the results remain coarse or incomplete.
Recent ones turn to 3D generative priors~\citep{yang2025instascene,ni2026decomvoxel} and complete objects far more convincingly, yet each object is still completed in isolation, with no account of its contact and support with its neighbors.
Physical consistency is addressed only through a stability loss~\citep{ni2024phyrecon} or by selecting stable candidates~\citep{xia2025holoscene}. \\
\textbf{Generation-based} methods instead obtain each object from a pretrained 3D generator~\citep{xiang2025trellis,sam3dteam2025sam3d,li2026mvsam3d,siddiqui2026shaper} conditioned on its image and then align it to the scene, which yields complete objects but ties them to the capture only loosely.
Such methods have been applied at room scale~\citep{xia2026simrecon,dong2026replicateanyscene,xu2026rescene,xia2026fire3d,qin2026lucida,sun2026garden} as well as to single images~\citep{yao2025cast,ma2026rest3d,li2026phiscene,huang2025midi,meng2026scenegen}, tabletops and workspaces~\citep{dong2026sam3dphys,chen2026ovow,ranawaka2026simfoundry}, and individual objects~\citep{wu2026gator}.
They produce complete objects, but typically align them to the capture only in pose and scale and keep the texture from the generator, so the seen part drifts from the observation.
\\
\textbf{Retrieval-based} methods~\citep{dai2024acdc,deitke2023phone2proc,yu2025metascenes,huang2025litereality} replace each object with a similar asset from a database, and \textbf{agent-based} methods~\citep{openai2026gpt6astra,yin2026viga,lin2026grase,xie2026codimrecon,huang2026literealityagent} let a language agent author the scene from the images with code or modeling tools.
Both yield clean, editable scenes, but these resemble the captured space rather than reconstruct it.

We combine the strengths of reconstruction- and generation-based methods: the seen part stays faithful as in reconstruction-based methods, the objects are complete as in generation-based methods, and the unseen part is made consistent with its surroundings.

\vspace{-3pt}
\subsection{Physics- and Relation-aware Scene Assembly}
Placing completed objects in a physically plausible arrangement is usually guided by support and contact relations.
Most methods~\citep{ma2026rest3d,li2026phiscene,yu2026picasso,xiang2026real2sim,xu2026rescene} fix the shape and adjust only the pose, as do the assembly stages of real-to-sim systems~\citep{xia2025holoscene,xia2026simrecon,yao2025cast,xie2026codimrecon}, which displaces the objects from where they were observed.
Only a few methods also adjust the shape: PhyRecon~\citep{ni2024phyrecon} optimizes SDFs with a physics loss but has no prior to complete unseen regions, and SPARCS~\citep{huang2026sparcs} and SimuScene~\citep{lee2026simuscene} correct shape and pose together but are limited to single-view tabletop scenes.
We refine the completed unseen geometry itself along the Structure Graph while keeping the seen part fixed, across entire scenes.

\section{Method}
\label{sec:method}

\begin{figure*}[!t]
\centering
\includegraphics[width=\linewidth]{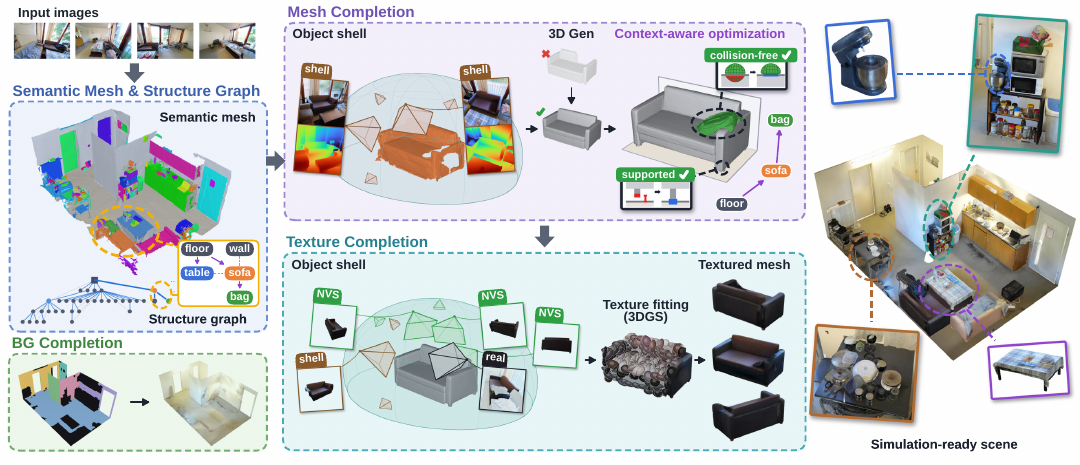}
\caption{Overview of FIRST. From the input images, we build a semantic mesh and a Structure Graph of physical relations between objects, and complete the background as planes. For each object, mesh completion generates a complete mesh from occluder-free object-centric shell views and refines it with context-aware optimization so that it is collision-free and supported. Texture completion then fits per-object 3D Gaussians to the real, shell, and synthesized views. The completed objects form a simulation-ready scene.}
\label{fig:pipeline}
\vspace{-13pt}
\end{figure*}

\subsection{Overview}
Given a single video of an indoor scene, {\algoname} reconstructs a faithful, photorealistic, and simulation-ready scene composed of complete per-object assets.
Our key principle is to distinguish the seen and unseen parts of every object: the seen part is kept faithful to the observation, while the unseen part is completed to be plausible and physically stable.
Fig.~\ref{fig:pipeline} shows the overall pipeline.
We first build the semantic mesh and the Structure Graph (Sec.~\ref{sec:scene_decom}), then complete the mesh of each object (Sec.~\ref{sec:completion}) and its appearance (Sec.~\ref{sec:texturing}), and finally assemble the scene for simulation (Sec.~\ref{sec:sim_assemble}).
See Appendix~\ref{sec:supp_impl} for details.

\subsection{Scene Decomposition}
\label{sec:scene_decom}
To complete each object, we need its observed geometry as the anchor of the completion and its physical relations with other objects as constraints on the unseen part.
We estimate camera poses with SfM and reconstruct a surface mesh and 3DGS~\citep{kerbl20233dgs} with CoMe~\citep{radl2026come}, supervised by depth and normal predictions~\citep{lin2026da3,hu2024metric3dv2}; the 3DGS is later used to render views of each object.
From the mesh, we then build the semantic mesh, the background planes (walls, floor, and ceiling), and the Structure Graph.
\\[4pt]
\textbf{Semantic Mesh.}
To divide the mesh into instances, we detect objects in the images with SAM~3~\citep{carion2026sam3}.
A VLM proposes its text prompts from a few keyframes, then inspects the resulting masks to revise prompts that miss or duplicate objects and to add box prompts for objects still undetected.
We associate detections across images by back-projecting each mask onto the mesh and adding it to the segment it overlaps most, or to a new one.
SAM~3 confidences are accumulated per face as votes for the segment.

Since the segments grow from imperfect 2D masks, an object may be split into several segments, and several segments may claim the same face, whereas completing objects requires exactly one instance per face.
We consolidate the segments in three steps.
First, segments are merged based on their accumulated confidences over the mesh faces, and each face then keeps a single instance.
Second, since the 3D result is a consensus over many views and thus more reliable than any single 2D mask, we project it back into the images, discard the SAM~3 masks inconsistent with it, and repeat the first step with the remaining masks.
Third, a VLM merges the remaining fragments of an object and corrects wrong labels through SoM~\citep{yang2023som} queries.
The result is the semantic mesh, which gives the observed surface of each object, \ie, its seen part.

\paragraph{Background Completion.}
Parts of the walls, floor, and ceiling are hidden behind objects and thus missing from the mesh.
We fit planes to the background faces of the semantic mesh, horizontal for floors and ceilings and vertical for walls, and extend them until they meet each other, obtaining background pieces that fully enclose the scene.
To texture each piece, we learn its seen regions from the input images with objects masked out, and fill its unseen regions by inpainting with YOEO~\citep{zhu2026yoeo}.

\paragraph{Structure Graph.}
Beyond separating the objects, we need their physical relations, such as which objects support, hold, or touch each other, to complete and place each object.
The Structure Graph (SG) represents instances and background pieces as nodes, and their physical relations (\eg, \textit{supported}, \textit{mounted}) as edges.
A VLM predicts the relations from multi-view SoM images.
The SG is used in later stages: it identifies each object’s occluders for completion, provides contacts for context-aware optimization (Sec.~\ref{sec:completion}), and determines which objects are fixed (Sec.~\ref{sec:sim_assemble}).

\subsection{Instance-wise Mesh Completion}
\label{sec:completion}
From the seen part of each object given by the semantic mesh, we complete the object by combining this observation with a pretrained 3D generative model.
The generator supplies the unseen part, the observations anchor the completed mesh, and a refinement guided by the Structure Graph reshapes it to fit its neighbors.

\paragraph{Instance Observation Filtering.}
The semantic mesh may still leave noise and fragments of neighboring objects in each instance.
We select \textit{instance views} among the input images by visibility, viewing angle, and projected size of the object while maximizing surface coverage.
We then clean the mesh and the masks against each other.
Faces not supported by the SAM~3 masks of these views are removed, giving the \textit{observed mesh}.
The observed mesh and masks serve as the reference for fitting.

\paragraph{Shell Image Construction.}
The input images often crop or occlude the object, so we render object-centric \textit{shell images} from the scene 3DGS at virtual cameras around the object, which we call \textit{shell views}.
Starting from the instance view with the highest observation quality, we choose the shell view directions by farthest point sampling (FPS) over the observed viewing directions.
For each direction, we place the camera close enough for the object to fill the image, but no closer than the input images were captured, to keep the rendering sharp.
We render the scene 3DGS from each shell view without the Gaussians of the occluders identified by the Structure Graph, correct the rendering artifacts with Difix~\citep{wu2025difix3d}, and inpaint the remaining occlusions with YOEO~\citep{zhu2026yoeo} where needed.
Finally, we extract the object mask of each shell image.

\vspace{2pt}\noindent\textbf{Mesh Initialization.}
We score each shell image by the visibility of the object, the fraction of its visible surface observed in the input images, and its resolution relative to them.
Among the shell images, we greedily select those that are highly scored and cover the most surface not yet covered, as inputs to the generator.
Conditioned on these images, their masks, and pointmaps from the scene geometry, MV-SAM3D~\citep{li2026mvsam3d} generates a complete textured mesh. Its pose and scale are then fitted by minimizing the silhouette error against the observed masks and the surface distance to the observed mesh.
Poorly fitted meshes are regenerated with different images or seeds.
For repeated objects such as identical chairs, we group instances with the same label using DINOv2~\citep{oquab2024dinov2} and color similarity, verify their shape and size against observations, and let each group share the mesh of its best-observed member, with poses fitted individually.

\vspace{6pt}
\begin{wrapfigure}{r}{0.5\linewidth}
\vspace{-\intextsep}
\centering
\includegraphics[width=\linewidth]{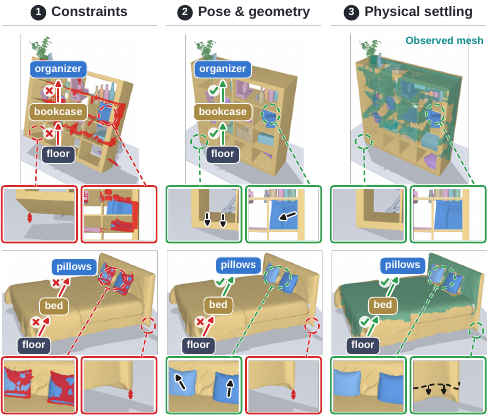}
\caption{Context-aware mesh refinement process
}
\label{fig:mesh_refine}
\end{wrapfigure}

\noindent\textbf{Context-aware Mesh Refinement.}
A mesh that is generated and fitted independently may penetrate its neighbors or float above its support, so we further refine its pose and geometry according to the relations in the scene (Fig.~\ref{fig:mesh_refine}).
We first build relation constraints by estimating contact regions, normals, and gaps from the Structure Graph and the scene geometry.
Then, starting from the supporting objects, we adjust the pose and scale of each object under both the observations and the contact and support constraints. Observation terms penalize distances from observed points to the mesh surface and silhouette errors against observed masks in visible regions.
The remaining contact and penetration errors are corrected locally with as-rigid-as-possible (ARAP) deformation and limited scale adjustment.
During deformation, we use vertices near observed surface points as soft anchors to suppress changes to the observed regions while preserving the generated topology as much as possible.
Finally, we use physics simulation to identify residual instabilities and select further pose and contact-geometry corrections based on physical stability and observation error.

\begin{table*}[t]
\centering
\footnotesize
\setlength{\tabcolsep}{2pt}
\renewcommand{\arraystretch}{1.1}
\caption{Reconstruction and simulation results on ScanNet++~\citep{yeshwanth2023scannetpp} and Seasoned Place~\citep{anonymous2026seasoned}, averaged over 8 and 2 scenes, respectively. A and S denote the scene before and after 10\,s of simulation. Comp.\ is the completeness in cm, R@$\tau$ is the surface recall at $\tau$\,cm, Stable@5 is the percentage of movable objects staying within 5\,cm and 5$^\circ$, and Recall is the instance matching recall (\%).}
\label{tab:scene_compare}
\begin{tabular}{clcccccccccccccc}
\toprule
 & \multirow{3}{*}{Method} &
\multicolumn{6}{c}{Geometry} &
\multicolumn{6}{c}{Appearance} &
Stability & \makecell{Instance\\matching} \\
\cmidrule(lr){3-8} \cmidrule(lr){9-14} \cmidrule(lr){15-15} \cmidrule(lr){16-16}
 & & \multicolumn{3}{c}{A} & \multicolumn{3}{c}{S} & \multicolumn{3}{c}{A} & \multicolumn{3}{c}{S} & A$\rightarrow$S & A \\
\cmidrule(lr){3-5} \cmidrule(lr){6-8} \cmidrule(lr){9-11} \cmidrule(lr){12-14} \cmidrule(lr){15-15} \cmidrule(lr){16-16}
 & & \makecell{Comp.$\downarrow$} & \makecell{R@3$\uparrow$} & \makecell{R@5$\uparrow$} &
\makecell{Comp.$\downarrow$} & \makecell{R@3$\uparrow$} & \makecell{R@5$\uparrow$} &
PSNR$\uparrow$ & SSIM$\uparrow$ & LPIPS$\downarrow$ &
PSNR$\uparrow$ & SSIM$\uparrow$ & LPIPS$\downarrow$ &
\makecell{Stable@5$\uparrow$} & \makecell{Recall$\uparrow$} \\
\midrule
\multirow{5}{*}{\rotatebox[origin=c]{90}{ScanNet++}}
 & HoloScene     & 6.9 & 0.339 & 0.492 & 7.5 & 0.311 & 0.462 & 18.47 & 0.736 & 0.462 & 17.44 & 0.720 & 0.482 & 14.3 & 35.7 \\
 & SimRecon      & 47.0 & 0.202 & 0.245 & 51.6 & 0.142 & 0.185 & 12.86 & 0.666 & 0.588 & 12.38 & 0.646 & 0.607 & 19.1 & 13.2 \\
 & DecomVoxel    & 9.4 & 0.483 & 0.616 & 10.4 & 0.438 & 0.572 & 13.01 & 0.603 & 0.535 & 12.58 & 0.583 & 0.555 & 21.1 & 57.7 \\
 & Astra         & 4.6 & 0.552 & 0.730 & 4.6 & 0.550 & 0.729 & 14.10 & 0.651 & 0.510 & 14.05 & 0.649 & 0.512 & 82.6 & 46.0 \\
 & \textbf{Ours} & \textbf{1.9} & \textbf{0.859} & \textbf{0.949} & \textbf{2.0} & \textbf{0.853} & \textbf{0.945} & \textbf{19.77} & \textbf{0.801} & \textbf{0.341} & \textbf{19.54} & \textbf{0.795} & \textbf{0.346} & \textbf{88.1} & \textbf{58.9} \\
\midrule
\multirow{5}{*}{\rotatebox[origin=c]{90}{Seasoned Place}}
 & HoloScene     & 6.7 & 0.335 & 0.513 & 7.1 & 0.317 & 0.498 & 14.06 & 0.602 & 0.509 & 14.06 & 0.589 & 0.522 & 11.3 & 49.0 \\
 & SimRecon      & 78.3 & 0.122 & 0.155 & 84.2 & 0.056 & 0.079 & 11.20 & 0.543 & 0.641 & 10.52 & 0.509 & 0.675 & 2.3 & 18.3 \\
 & DecomVoxel    & 11.0 & 0.326 & 0.446 & 12.4 & 0.271 & 0.383 & 13.40 & 0.561 & 0.552 & 11.61 & 0.511 & 0.612 & 11.7 & 56.7 \\
 & Astra         & 5.4 & 0.586 & 0.753 & 5.4 & 0.585 & 0.752 & 11.97 & 0.530 & 0.559 & 11.94 & 0.529 & 0.559 & \textbf{94.4} & 49.8 \\
 & \textbf{Ours} & \textbf{3.2} & \textbf{0.629} & \textbf{0.835} & \textbf{3.2} & \textbf{0.626} & \textbf{0.833} & \textbf{15.63} & \textbf{0.649} & \textbf{0.428} & \textbf{15.49} & \textbf{0.646} & \textbf{0.433} & 91.1 & \textbf{61.0} \\
\bottomrule
\end{tabular}
\end{table*}

\subsection{Instance-wise Texturing}
\label{sec:texturing}
Given the refined mesh of an object, we give it a photorealistic appearance that stays faithful to the observation and is consistent with it on the unseen part.
We first synthesize images at unseen viewpoints with a novel view synthesis (NVS) model conditioned on the shell images and the completed geometry, and then fit per-object Gaussians jointly to the input, shell, and synthesized images.
Fitting Gaussians to images, rather than generating a texture directly~\citep{liang2025unitex,zhao2025hunyuan3d,zeng2024paint3d}, allows us to use the real observations as optimization targets for fidelity, a prior trained on real photographs for photorealism on unseen surfaces, and view-dependent appearance that a single texture cannot represent.
\\[4pt]
\textbf{Novel view synthesis.}
The shell views cover only the observed directions. We place additional viewpoints on a fixed spherical grid around the object, keeping only the directions that no shell view covers.
We then synthesize the images at these viewpoints with MoAI~\citep{kwak2026moai}.
For each target viewpoint, the reference set consists of three shell images, the one in which the object appears largest and the two nearest to the target, and a rendering of the texture generated by MV-SAM3D at the target. This rendering supplies a plausible appearance for the surfaces that no shell image observes.
MoAI is conditioned on these reference images and on pointmaps rendered from the mesh at the reference and target viewpoints, so the synthesized view is grounded in the completed geometry.

\paragraph{Gaussian fitting.}
We place Gaussians on the mesh surface and learn their view-dependent colors, keeping each Gaussian anchored to the surface.
Initialized from the generated texture, they are fitted to the input images in which the object is visible, the shell images, and the synthesized images, by minimizing a photometric loss within the object mask of each image.

\subsection{Simulation-Ready Assembly}
\label{sec:sim_assemble}
Given the completed and textured objects, we assemble them into a simulation-ready scene.
We place all objects into a single scene at once, at their reconstructed world poses. No placement optimization, settling, or depenetration is performed, since the relations between objects have already been resolved in their geometry (Sec.~\ref{sec:completion}).
For the same reason, we use the completed mesh itself as the collision shape rather than a convex approximation, so that the contact surfaces refined in Sec.~\ref{sec:completion} are the ones used in simulation.
The Gaussians of each object are attached to it and follow its rigid motion.

\setlength{\textfloatsep}{12pt plus 2pt minus 4pt}
\section{Experiment}
\label{sec:experiment}
\begin{figure*}[!t]
\centering
\includegraphics[width=\linewidth]{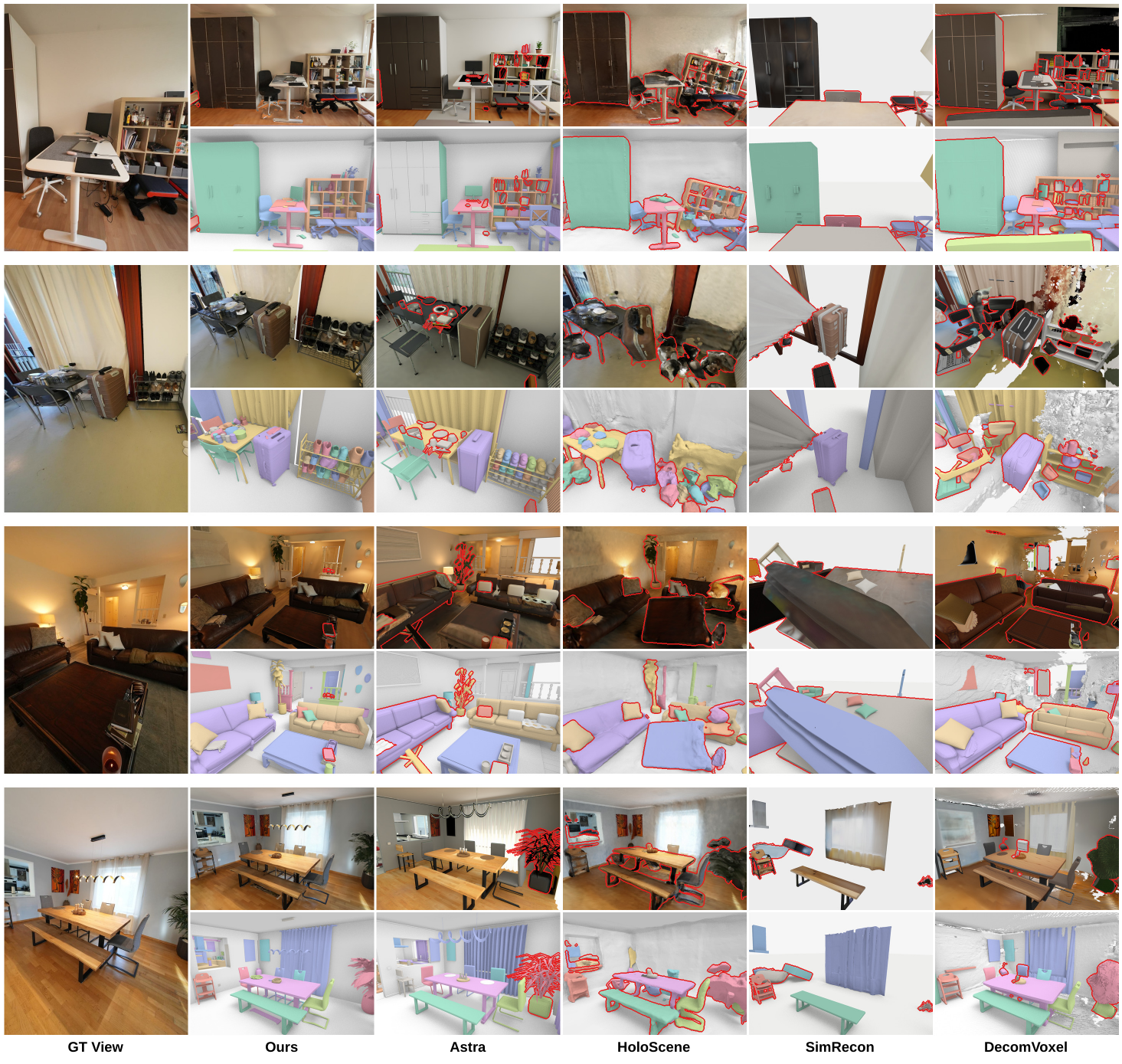}
\caption{Qualitative comparison after simulation (S) on four ScanNet++ scenes, showing renderings and object instances in color. Red outlines mark objects that move more than 5\,cm or rotate more than 5$^\circ$ during simulation.}
\label{fig:scene_compare}
\end{figure*}

\subsection{Setting}
\label{sec:setting}
\paragraph{Datasets.}
We evaluate on two datasets of real indoor scenes: ScanNet++~\citep{yeshwanth2023scannetpp} and Seasoned Place~\citep{anonymous2026seasoned}. ScanNet++ provides laser-scanned geometry, high-resolution DSLR images with held-out test views, and instance-level semantic annotations. We select 8 scenes that cover multi-room, single-room, and office environments.
Seasoned Place records real indoor places over months as their objects are moved, providing a separately scanned complete mesh and appearance of every object and its pose tracked over time.
This enables evaluation against real ground truth of the unseen part of each object and the scene after its objects are moved, which is not possible on ScanNet++.
\\[4pt]
\textbf{Evaluation metrics.}
For geometry, we evaluate the reconstructed surface against the seen part\footnote{Ground-truth surface points visible in at least 10 training views.} of the ground-truth surface.
We report completeness, the mean distance from seen ground-truth points to the reconstruction, and recall (R@$\tau$), the fraction of these points within distance $\tau$ of the reconstruction.
For appearance, we report PSNR, SSIM, and LPIPS between Isaac Sim renderings and held-out test images.
On Seasoned Place, where each object has complete ground-truth geometry and appearance, we also report the F-score and the same appearance metrics on each object as a whole.
For stability, we report the ratio of physically stable objects where an object is counted as stable if it moves less than 5~cm and rotates less than 5$^\circ$ during 10 seconds of simulation.
Instance matching measures how many objects in the scene are reconstructed as separate instances: the recall of ground-truth objects under one-to-one Hungarian matching, where a pair is matched if its 3D IoU exceeds 0.1 and an LLM judges the two labels to refer to the same kind of object. Further details of the setting are provided in Appendices~\ref{sec:supp_baselines}, \ref{supp:seasoned}, and~\ref{sec:supp_eval}.

\textbf{Baselines.}
We compare with four recent methods that cover the main approaches.
HoloScene~\citep{xia2025holoscene} is a leading photorealistic real-to-sim method that reconstructs every object as a separate asset with Gaussian appearance.
DecomVoxel~\citep{ni2026decomvoxel} keeps the observed geometry of each object and completes the rest with a 3D generative prior.
SimRecon~\citep{xia2026simrecon} instead generates each object from its best view and assembles the scene in a physics simulator following a scene graph.
Finally, we also compare with GPT-6 Astra~\citep{openai2026gpt6astra}, a recent general-purpose agent, which we use to author the entire scene in Blender from the input images.

\subsection{Scene Reconstruction Under Simulation}
We evaluate each scene before (A) and after (S) simulation to measure whether it stays faithful to the capture under physics. Table~\ref{tab:scene_compare} compares the methods in the fidelity of geometry and appearance, physical stability, and instance matching recall, and Fig.~\ref{fig:scene_compare} shows qualitative results. Appendix~\ref{sec:supp_results} provides additional qualitative results, runtime, and API cost.

Our method achieves the highest surface recall at both 3 cm and 5 cm, with less than half the completeness error of the best baseline on ScanNet++ (1.9 vs.\ 4.6 cm), and the best appearance on all three metrics. This fidelity is preserved after simulation: our recall barely changes from A to S, whereas DecomVoxel and SimRecon lose accuracy as their objects move.

Our method also keeps 88.1\% and 91.1\% of the movable objects in place on ScanNet++ and Seasoned Place, while HoloScene, SimRecon, and DecomVoxel keep at most 21.1\%.
Astra is similarly stable because it authors non-overlapping objects already resting on their supports, but the stable ratio does not check where objects are, and its scenes cover far less of the captured surface (R@3 0.552 vs.\ 0.859 on ScanNet++).
Finally, our method recovers the most objects, as shown by its instance matching recall.

\begin{table*}[t]
\centering
\footnotesize
\setlength{\tabcolsep}{2pt}
\renewcommand{\arraystretch}{1.05}
\caption{Instance completion and rearrangement on Seasoned Place~\citep{anonymous2026seasoned}, averaged over 2 scenes. For completion, matched objects are aligned on their seen parts, R@3 is split into seen and unseen parts, and CD is in cm. Rearranged scenes are evaluated after moving the objects to later poses and simulating for 10\,s; Stable@5 follows Table~\ref{tab:scene_compare}.}
\label{tab:instance}
\begin{tabular}{lcccccccccccccc}
\toprule
 & \multicolumn{7}{c}{Instance completion} & \multicolumn{6}{c}{Rearranged scene} \\
\cmidrule(lr){2-8} \cmidrule(lr){9-14}
Method & \makecell{R@3\\seen$\uparrow$} & \makecell{R@3\\unseen$\uparrow$} & F@3$\uparrow$ & CD$\downarrow$ & PSNR$\uparrow$ & SSIM$\uparrow$ & LPIPS$\downarrow$ &
F@3$\uparrow$ & F@5$\uparrow$ & PSNR$\uparrow$ & SSIM$\uparrow$ & LPIPS$\downarrow$ & \makecell{Stable@5$\uparrow$} \\
\midrule
HoloScene     & 0.840 & 0.606 & 0.662 & 3.5 & 17.08 & 0.892 & 0.198 & 0.320 & 0.492 & 13.68 & 0.582 & 0.541 & 10.1 \\
SimRecon      & 0.799 & 0.621 & 0.681 & 4.9 & 18.05 & 0.899 & 0.125 & 0.098 & 0.132 & 10.94 & 0.526 & 0.667 & 9.2 \\
DecomVoxel    & 0.841 & 0.666 & 0.711 & 3.4 & 18.30 & 0.906 & 0.112 & 0.259 & 0.373 & 11.68 & 0.502 & 0.615 & 11.5 \\
Astra         & 0.803 & 0.674 & 0.717 & 5.0 & 19.65 & 0.909 & \textbf{0.110} & 0.425 & 0.561 & 12.03 & 0.524 & 0.566 & \textbf{87.1} \\
\midrule
\textbf{Ours} & \textbf{0.923} & \textbf{0.792} & \textbf{0.843} & \textbf{1.9} & \textbf{20.59} & \textbf{0.919} & 0.165 & \textbf{0.592} & \textbf{0.782} & \textbf{14.15} & \textbf{0.592} & \textbf{0.474} & 84.2 \\
\bottomrule
\end{tabular}
\end{table*}

\begin{figure*}[!t]
\centering
\includegraphics[width=\linewidth]{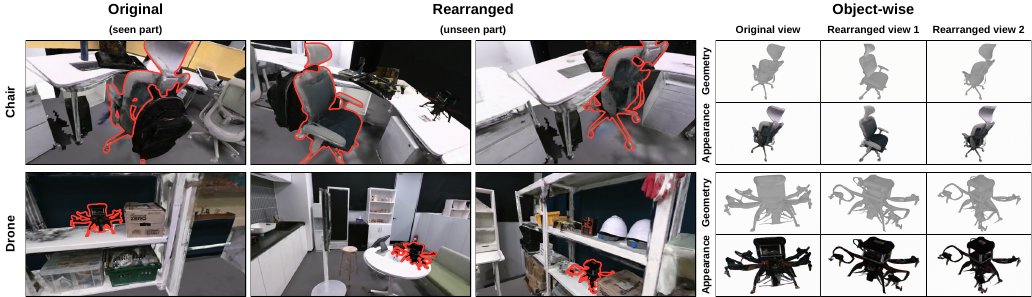}
\caption{Rearrangement on Seasoned Place. Each object (red outline) is shown at its original pose, where mostly its seen part is visible, and at its later tracked poses in the rearranged scenes, where its unseen part is revealed. Object-wise: the completed geometry (top) and appearance (bottom).}
\label{fig:completion}
\vspace{-4pt}
\end{figure*}

\begin{table*}[t]
\centering
\scriptsize
\renewcommand{\arraystretch}{0.95}

\begin{minipage}[t][2.4cm][t]{0.47\textwidth}
\centering
\begin{tabular*}{\linewidth}{@{\extracolsep{\fill}}lcccc}
\toprule
 & Seg. \# & R@0.1 $\uparrow$ & P@0.1 $\uparrow$ & F1@0.1 $\uparrow$ \\
\midrule
Initial segments & 324 & 66.2 & 30.8 & 41.5 \\
+ Confidence merging & 557 & \textbf{79.0} & 24.1 & 35.6 \\
+ 3D-consistent filtering & 254 & 73.8 & 42.7 & 53.2 \\
+ VLM merging (Ours) & \textbf{175} & 68.9 & \textbf{57.9} & \textbf{62.2} \\
\bottomrule
\end{tabular*}
\vfill
\subcaption{Semantic mesh}
\label{tab:abl_semantic}
\end{minipage}\hfill
\begin{minipage}[t][2.4cm][t]{0.47\textwidth}
\centering
\setlength{\tabcolsep}{2pt}
\begin{tabular*}{\linewidth}{@{\extracolsep{\fill}}lcccc}
\toprule
 & CD $\downarrow$ & F@3 $\uparrow$ & R seen@3 $\uparrow$ & R unseen@3 $\uparrow$ \\
\midrule
Input views & 3.11 & 74.0 & 87.3 & 68.5 \\
Rendered views & 3.18 & 76.6 & 88.7 & 71.6 \\
+ Occ. removal (Ours) & \textbf{3.05} & \textbf{77.6} & \textbf{89.3} & \textbf{73.1} \\
\bottomrule
\end{tabular*}
\vfill
\subcaption{View selection}
\label{tab:abl_view}
\end{minipage}

\vspace{4pt}

\begin{minipage}[t][2.0cm][t]{0.47\textwidth}
\centering
\setlength{\tabcolsep}{2pt}
\begin{tabular*}{\linewidth}{@{\extracolsep{\fill}}lccccc}
\toprule
 & Pen.\,\# $\downarrow$ & Stable@1 $\uparrow$ & Stable@5 $\uparrow$ & Comp S $\downarrow$ & F@5 S $\uparrow$ \\
\midrule
w/o refinement & 609 & 7.4 & 44.6 & 2.73 & 79.1 \\
Ours & \textbf{0} & \textbf{77.9} & \textbf{89.6} & \textbf{2.62} & \textbf{80.3} \\
\bottomrule
\end{tabular*}
\vfill
\subcaption{Mesh refinement}
\label{tab:abl_refine}
\end{minipage}\hfill
\begin{minipage}[t][2.0cm][t]{0.47\textwidth}
\centering
\begin{tabular*}{\linewidth}{@{\extracolsep{\fill}}lccc}
\toprule
 & PSNR $\uparrow$ & SSIM $\uparrow$ & LPIPS $\downarrow$ \\
\midrule
Generated texture & 20.46 & 0.911 & \textbf{0.164} \\
+ Input views & 20.34 & 0.905 & 0.177 \\
+ Rendered \& synth. views (Ours) & \textbf{20.59} & \textbf{0.919} & 0.165 \\
\bottomrule
\end{tabular*}
\vfill
\subcaption{Texturing}
\label{tab:abl_texture}
\end{minipage}

\caption{Ablation studies. (a) is evaluated on ScanNet++, (b) and (d) on Seasoned Place, where (b) uses only occluded objects, and (c) on both datasets. CD and Comp are in cm, and Pen.~\# counts interpenetrating pairs before simulation.}
\label{tab:ablation}
\end{table*}

\subsection{Scene Completion Beyond the Observation}
We now evaluate the unseen parts, using Seasoned Place, which provides the complete ground-truth geometry and appearance of every object and its pose over time.
We consider two settings: the completion of individual objects, and the rearrangement of objects in the scene, both of which test the surfaces that the input never observed (Table~\ref{tab:instance}, Fig.~\ref{fig:completion}).

For the completion of individual objects, we align each reconstructed object to its matched ground-truth mesh using only the seen part, so that errors in the unseen part are not hidden by the alignment. Our method achieves the highest recall on both the seen and unseen parts, raising the unseen recall from 0.674 to 0.792, and the best F-score and Chamfer distance.
Notably, our method reconstructs the most instances (Table~\ref{tab:scene_compare}), so these scores also cover weakly observed objects that are harder to complete.
Our renderings also achieve the highest PSNR and SSIM.

In the rearrangement test, which further examines the plausibility of the completed objects, we move the reconstructed objects to their tracked poses at a later time and compare the simulated scene with the scene captured at that time. Our method matches the rearranged scene best in both geometry and appearance, improving F@5 from 0.561 to 0.782. Astra keeps slightly more objects stable, but its scenes deviate far more from the capture, whereas the other baselines keep at most 11.5\% of their objects in place.

\subsection{Ablation Study}
\label{sec:ablation}
Table~\ref{tab:ablation} compares our full method with variants that remove or replace one component at a time.
\\[2pt]
\textbf{Semantic mesh.}
Confidence merging raises recall but increases the segment count (Seg.~\#), lowering precision. 3D-consistent mask filtering and VLM merging then remove the over-segmented fragments, bringing the segment count close to the ground truth and nearly doubling the precision at a comparable recall.
\\[2pt]
\textbf{View selection.}
Since most objects are unoccluded, we evaluate on the occluded ones. Rendered views cover more directions than the input frames and raise the unseen recall from 68.5 to 71.6, and removing the occluders improves every metric further, as neighboring objects no longer leak into the generated shape.
\\[2pt]
\textbf{Mesh refinement.}
Without refinement, the assembled scenes contain 609 interpenetrating object pairs, which refinement removes entirely. The stable ratio thus rises from 44.6\% to 89.6\% at 5 cm and 5° and from 7.4\% to 77.9\% at 1 cm and 1°, whereas without refinement the simulated scene drifts further from the capture.
\\[2pt]
\textbf{Texturing.}
Fitting the generated texture to the input images alone lowers every metric, since these images cover only the seen part and leave it inconsistent with the unseen part. Adding the rendered and synthesized views supervises the whole object, yielding the highest PSNR and SSIM.

\section{Conclusion}
We presented {\algoname}, which reconstructs a faithful, photorealistic, and simulation-ready scene composed of complete per-object assets from a single video.
Throughout the pipeline, it distinguishes the seen and unseen parts of every object: the seen part is kept as observed, while the unseen part is completed with a generative prior and refined to fit its neighbors.
The semantic mesh and the Structure Graph provide the observed surface of each object and the relations between objects, context-aware refinement lets each object rest stably where it was observed, and per-object Gaussians fitted to real and synthesized views give each object a photorealistic appearance consistent with the observation.
On ScanNet++ and Seasoned Place, {\algoname} achieves the most accurate geometry and appearance, preserved after physics simulation, and is more accurate than existing methods on the unseen parts, both in object completion and after its objects are moved.

{
    \small
    \bibliographystyle{ieeenat_fullname}
    \bibliography{bib}
}

\clearpage
\setlength{\textfloatsep}{20pt plus 2pt minus 4pt}
\appendix
\pdfbookmark[0]{Appendix}{appendix}%
{\titlefont\raggedright Appendix\par}
\vskip 16pt
\section{Implementation Details}
\label{sec:supp_impl}

\subsection{Scene Decomposition}
\label{sec:supp_scene_decom}

Fig.~\ref{fig:semantic_pipeline} shows the full pipeline of scene decomposition.

\subsubsection{Mesh and 3DGS Reconstruction}
\label{sec:supp_recon}

We estimate camera poses with COLMAP~\citep{schoenberger2016sfm} (SIFT, sequential matching), keeping the result of its incremental mapper or GLOMAP~\citep{pan2024glomap} with fewer trajectory jumps and outliers, and align it to metric scale with Metric3D-v2~\citep{hu2024metric3dv2} depth; for ScanNet++, we use the provided camera poses.

Since CoMe~\citep{radl2026come} uses RGB only and fails on windows and glossy surfaces, we add normal supervision from Metric3D-v2~\citep{hu2024metric3dv2} and confidence-weighted depth supervision from DA3~\citep{lin2026da3}, and initialize the Gaussians from the DA3 depth instead of sparse SfM points.
DA3 is run on chunks of images with their SfM poses, cropped to a 100$^\circ$ field of view where it is accurate, and each chunk is rescaled to the SfM points.

\subsubsection{Vocabulary Extraction}
\label{sec:supp_prompt}

To keep the VLM cost low, we select keyframes based on their coverage of the scene mesh and their resolution.
Let $C_g(\mathcal{S})$ be the fraction of the scene mesh surface seen by the views $\mathcal{S}$ at a resolution of at least $g$~px/cm$^2$.
We select the keyframes $\mathcal{K}$ from the input views $\mathcal{V}$ by
\begin{equation}
\mathcal{K} = \operatorname*{arg\,min}_{\mathcal{S} \subseteq \mathcal{V}} |\mathcal{S}|
\quad \text{s.t.} \quad C_{g_\text{lo}}(\mathcal{S}) \geq \tau_\text{lo}, \;\; C_{g_\text{hi}}(\mathcal{S}) \geq \tau_\text{hi},
\end{equation}
where the low resolution $g_\text{lo}=1$ ensures coverage of the whole scene and the high resolution $g_\text{hi}=8$ ensures close-up views.
We set $\tau_\text{lo}$ and $\tau_\text{hi}$ to 80\% and 51\% of the coverage reachable with all views, and solve the problem greedily.

We then extract the vocabulary of the scene, \ie, the text and box prompts of its objects, with a VLM.
Throughout scene decomposition, we use \texttt{GPT-6.1 Sol} as the VLM.
The VLM first proposes prompts from a task description and all keyframes, but since these usually miss some objects in the scene, we refine them for up to three rounds.
In each round, we run SAM~3 on the keyframes with the latest prompts, and find the prompts with no detections and the pairs of prompts that detect the same region (mask IoU $\geq$ 0.5).
The VLM then receives these prompts, the history of previous attempts, and all keyframes in which the detected pixels are masked out, and returns prompts to remove, add, and revise.
Finally, for objects that remain undetected, the VLM returns a bounding box per keyframe for each such object, which we use as box prompts.

\subsubsection{Mesh-based Instance Tracking}
\label{sec:supp_tracking}

\begin{figure}[!t]
\centering
\setlength{\dimen0}{0.331\textwidth}\edef\semimgh{\the\dimen0}%
\begin{minipage}[t]{0.53\textwidth}
\centering
\parbox[c][\semimgh][c]{\linewidth}{\centering\includegraphics[width=\linewidth]{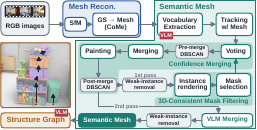}}
\caption{\textbf{Scene decomposition pipeline}, from input images to the semantic mesh and the Structure Graph.}
\label{fig:semantic_pipeline}
\end{minipage}\hfill
\begin{minipage}[t]{0.45\textwidth}
\centering
\parbox[c][\semimgh][c]{\linewidth}{\centering\includegraphics[width=\linewidth]{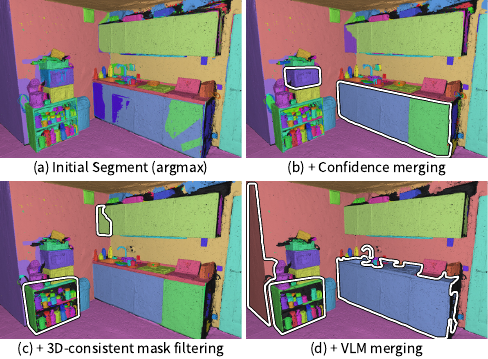}}
\caption{\textbf{Semantic mesh after each consolidation step.} In (a), each face takes the segment with the most votes (argmax) before any consolidation.}
\label{fig:semantic_3steps}
\end{minipage}
\end{figure}
Using the scene mesh as a shared reference, we link the SAM~3 masks detected independently in each image into object segments by alternating between the 2D masks and the 3D mesh.
For each image, we run SAM~3 with the text and box prompts and make the masks mutually exclusive by giving each overlapping pixel to the more confident mask.
For each mask, we render every segment, \ie, a set of mesh faces, with the same prompt into the image, and assign the mask to the segment with the highest IoU if it is at least 0.3, or start a new segment otherwise.
The mask is then back-projected onto the mesh, adding the faces it covers to the segment and accumulating its SAM~3 confidence on them as votes for consolidation (Sec.~\ref{sec:supp_consolidation}).

\subsubsection{Semantic Mesh Consolidation}
\label{sec:supp_consolidation}

As described in Sec.~\ref{sec:scene_decom}, we consolidate the segments in three steps: confidence merging, 3D-consistent mask filtering, and VLM merging.
Fig.~\ref{fig:semantic_3steps} shows the semantic mesh after each step.
Weak-instance removal is applied twice, before mask filtering and after VLM merging.
It removes instances with an area below 50\,cm$^2$ and a normalized confidence $w$ below 1, or an area below 200\,cm$^2$ and $w$ below 0.1, where $w$ is the mean accumulated confidence of the faces divided by its area-weighted median over the scene.
\paragraph{Confidence merging.}
Pre-merge DBSCAN splits each segment into the connected components of its faces on the face graph, discarding components smaller than 0.2\% of the segment area and turning the others into separate segments.
Merging then compares segments by their accumulated votes.
Let $c_{f,i}$ be the SAM~3 confidence accumulated on face $f$ for segment $i$, and $a_f$ the area of face $f$.
We represent each segment by the area-weighted vote vector $\mathbf{u}_i = (a_f \, c_{f,i})_{f \in \mathcal{F}}$, and measure the similarity of two segments that share at least one face by
\begin{equation}
s(i,j) = \frac{\mathbf{u}_i^\top \mathbf{u}_j}{\|\mathbf{u}_i\| \, \|\mathbf{u}_j\|}.
\end{equation}
Two segments are linked if $s(i,j) \geq \tau_{ij}$, where $\tau_{ij} = 0.1$ for segments with the same prompt and $0.7$ otherwise, and are grouped by complete linkage so that every pair in a group is linked.
Painting assigns each face a single instance: among the instances whose confidence on the face is at least 80\% of the highest, the one with the smallest area.
Post-merge DBSCAN only absorbs components of an instance smaller than both 30\% of the instance area and 50\,cm$^2$ into their neighbors by majority vote, without splitting the instance.
\paragraph{3D-consistent mask filtering.}
The first confidence merging accepts all SAM~3 masks, including false detections, masks spanning two objects, and masks leaking into the background, which contaminate the votes and cause over-merging or small fragments.
Since the resulting semantic mesh combines many views in 3D and is more reliable than any single 2D mask, we render each instance into every image (instance rendering) and keep only the SAM~3 masks whose precision, \ie, the fraction of their pixels inside the rendered region, is at least 0.7 (mask selection).
Voting and confidence merging are then repeated with the selected masks, completing one round of self-refinement.
\begin{figure*}[!t]
\centering
\includegraphics[width=\linewidth]{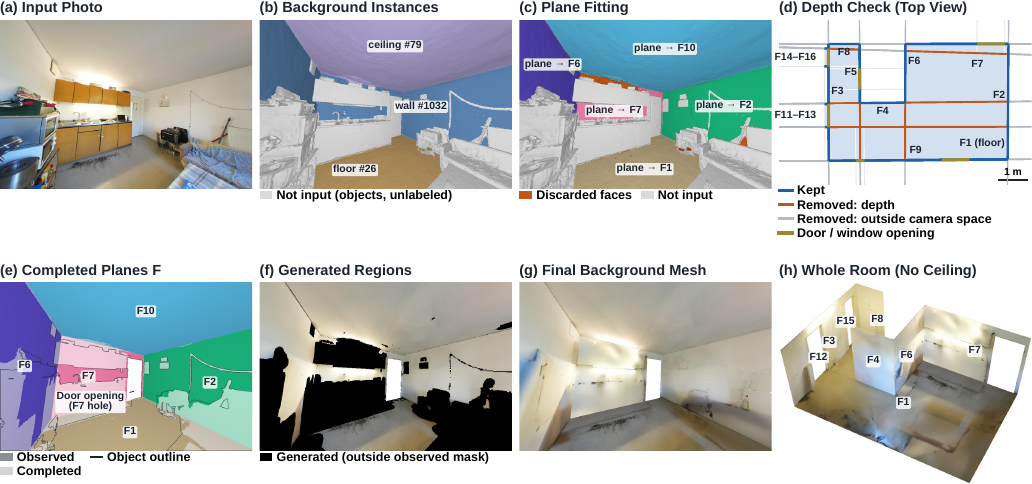}
\caption{\textbf{Background completion.} Planes fitted to the background faces (b, c) are extended and split where they meet, and regions that contradict the observed depth or lie outside the camera space are removed (d), leaving the background pieces (e). Each piece learns its seen regions from the input images, and its unseen regions (black in f) are inpainted with YOEO~\citep{zhu2026yoeo} (g, h). F$k$ denotes the $k$-th background piece, \ie, a planar region of the completed background, and \#$n$ denotes an instance of the semantic mesh.}
\label{fig:bg_completion}
\end{figure*}
\paragraph{VLM merging.}
This step merges over-segmented instances and corrects wrong labels through VLM reasoning.
We select candidate pairs whose 3D gap is smaller than the size of the smaller instance, and ask the VLM whether to merge each pair through Set-of-Marks (SoM) prompting~\citep{yang2023som}.
The views for the SoM queries are selected greedily as the minimal set in which every pair is seen at least twice, at a large size, and from diverse angles.
The answers from these views are combined by a vote weighted by the confidence the VLM reports for each answer.
The second weak-instance removal then yields the final semantic mesh.

\vspace{15pt}
\subsubsection{Background Completion}
\label{sec:supp_bg}

We collect the faces of the instances labeled wall, floor, or ceiling in the semantic mesh, and fit planes to them by grouping faces with similar normals.
We set the up direction from the normals of the floor and ceiling planes, and the main wall direction as the area-weighted mean of the wall normal angles with a period of 90$^\circ$; wall planes deviating by more than 15$^\circ$ from the main wall directions are discarded.
The remaining planes are extended beyond the house and divided into regions by their intersection lines with each other.
We then cast rays from the input views and remove the regions that a ray crosses before reaching the wall, floor, or ceiling surface of the mesh, since such regions block space that is actually empty.
We also remove the regions outside the camera space, \ie, the space enclosed by the remaining planes in which the cameras moved.
For the door and window instances, we fit a rectangle to each and cut a matching opening in its wall, adding a frame where it is recessed.
Finally, we remove regions with open boundary edges and regions overlapping other planes, and clean up small artifacts, yielding the completed background mesh.
Fig.~\ref{fig:bg_completion} illustrates these steps.

\begin{figure*}[!t]
\centering
\includegraphics[width=\linewidth]{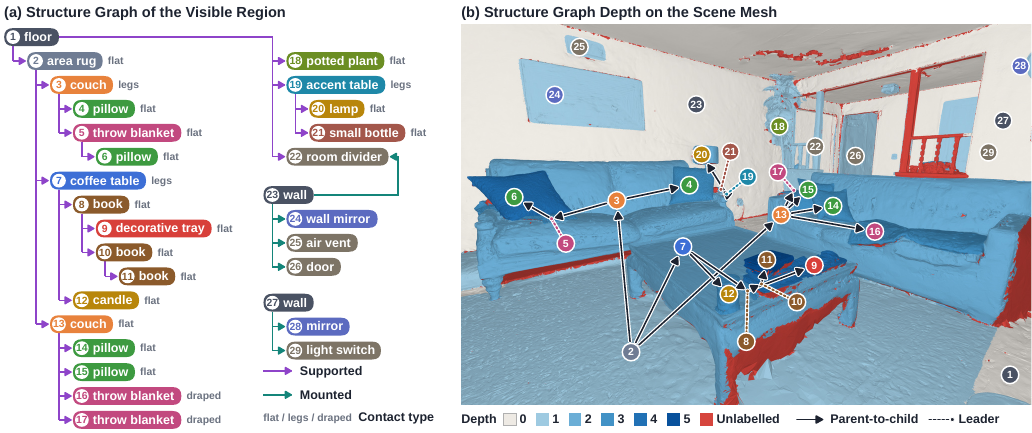}
\caption{\textbf{Structure Graph of a scene region.}
(a) Structure Graph of the nodes visible in the view; each child is indented under its parent.
(b) Scene mesh colored by node depth in the graph, where depth 0 denotes floor, wall, and ceiling nodes.
Arrows link parent objects to their children, and numbered badges match the nodes in (a).}
\label{fig:sg}
\end{figure*}
On the completed background mesh, the regions seen in the input images are learned as a vertex-colored mesh, whose vertex colors are optimized against the input images with objects masked out.
The regions occluded by objects are filled by inpainting with YOEO~\citep{zhu2026yoeo}, where the masks around objects marked as free in the Structure Graph (Sec.~\ref{sec:supp_sg}) are dilated to remove their shadows.
Pieces with little observation, mostly small fragments, are filled with a single color, the median color of the neighboring pieces.

\subsubsection{Structure Graph Construction}
\label{sec:supp_sg}

Fig.~\ref{fig:sg} shows the Structure Graph of a scene region.
We query the VLM only for pairs of instances within 20\,cm of each other in 3D.
For every pair, the VLM can choose touching, none, or noise, and additionally supported or same for an object--object pair, supported for an object--floor pair, mounted for an object--wall pair, and suspended for an object--ceiling pair.
As in VLM merging (Sec.~\ref{sec:supp_consolidation}), each pair is judged in two views, but here a third view is queried when the two answers differ, and the final relation is decided by majority vote.
Once the Structure Graph is built from these answers, we further query the VLM for the physical properties of each node (\eg, material, mass, friction, and restitution) and the contact type of each edge (\eg, hanging, draped, inside, legs, edge, flat, side, and leaning).
These are used in context-aware optimization and in simulation with Isaac Sim.
In simulation, we fix the background pieces, structural instances, and objects mounted, suspended, or hanging, and leave all other objects free.

\begin{figure*}[t]
\centering
\includegraphics[width=\linewidth]{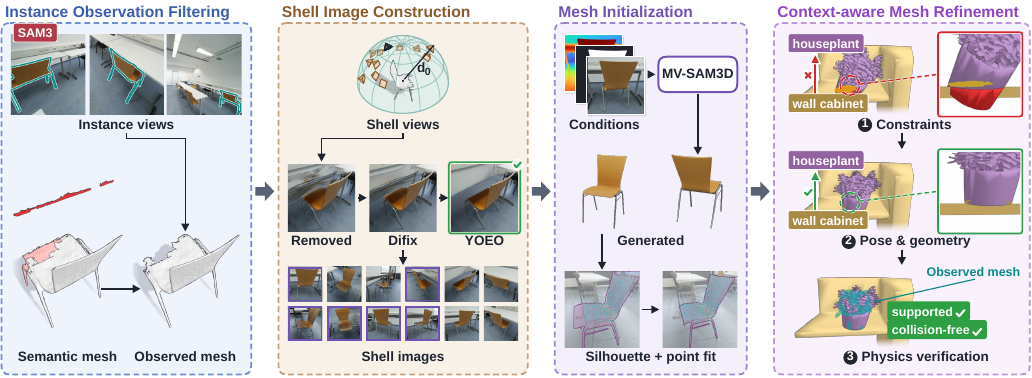}
\caption{\textbf{Mesh completion pipeline.} The pipeline includes instance observation filtering, shell image construction, mesh initialization, and context-aware mesh refinement. Blue-green indicates observations, red marks removed fragments or penetration, and yellow denotes contacts.}
\label{fig:supp-a2-framework}
\end{figure*}

\subsection{Instance-wise Mesh Completion}
\label{sec:supp_completion}

Fig.~\ref{fig:supp-a2-framework} summarizes the four stages. Instance Observation Filtering establishes the observation references, and Shell Image Construction prepares the generation inputs. Mesh Initialization fits a generated mesh to these observations, while Context-aware Mesh Refinement uses the Structure Graph and physics verification to refine contacts and stability. Together, these stages complete unseen geometry in agreement with the scene while preserving observed surfaces and positions.

\subsubsection{Instance Observation Filtering}
\label{sec:supp_completion_filtering}
We cross-check instance geometry and image masks to obtain the observed mesh and observed masks used in subsequent fitting.

\begin{figure*}[t]
\centering
\includegraphics[width=\linewidth]{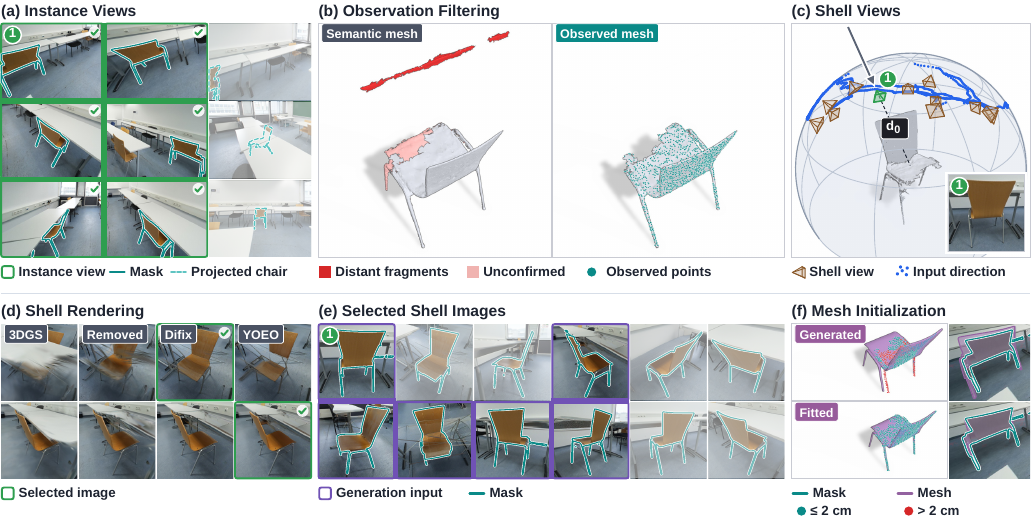}
\caption{\textbf{From observations to mesh initialization.} (a,b) Instance views and mask-supported mesh filtering. (c) Shell views and framing distance $d_0$. (d) Rendering, occluder removal, Difix, and YOEO; green frames mark selected images. (e) Purple frames mark generation inputs. (f) Generated and fitted meshes (purple); blue-green/red points lie within/beyond 2\,cm of the mesh.}
\label{fig:supp-a2-observation-shell}
\end{figure*}

\paragraph{Instance view selection.}
We select instance views with high observation quality and little redundancy. Among input views that sufficiently contain the object, we rank view $v$ of object $i$ by
\begin{equation}
    q_{iv}^{\mathrm{obs}}=\beta_{iv}\gamma_{iv}
    \sqrt{\min(1,n_{iv}/n_{\mathrm{sat}})}.
    \label{eq:supp-completion-view-quality}
\end{equation}
Here $\beta_{iv}$ is the unoccluded fraction of front-facing surface samples, $\gamma_{iv}$ is the mean cosine between visible surface normals and viewing directions, and $n_{iv}$ is the rendered pixel count; $n_{\mathrm{sat}}$ caps the size contribution. We add highly ranked views while reducing redundancy in viewing direction and camera position (Fig.~\ref{fig:supp-a2-observation-shell}a).

\paragraph{Instance mesh filtering.}
We aggregate mask support across views to remove fragments from other objects and noise.
SAM~3 masks are back-projected onto the mesh, using verification views whose masks agree with the instance rendering.
The support of face $f$ is
\begin{equation}
    s_f=\frac{\sum_{v\in\mathcal V_f}w_{fv}\,
    \mathbf1[\pi_v(c_f)\in E_{iv}]}{\sum_{v\in\mathcal V_f}w_{fv}}.
    \label{eq:supp-completion-face-support}
\end{equation}
Here $c_f$ is the face center, $\pi_v$ is image projection, $E_{iv}$ is the verification mask, and $\mathcal V_f$ contains verification views that see the face. The weight $w_{fv}$ combines projected area and distance from the mask boundary, reducing uncertain boundary evidence.
We retain sufficiently supported faces and remove isolated fragments (Fig.~\ref{fig:supp-a2-observation-shell}b).

\paragraph{Instance mask refinement.}
We obtain observed masks consistent with the instance geometry. Using the label render and observed-mesh render as references, we select the SAM~3 candidate with the highest boundary-tolerant IoU, which allows small projection errors near the boundary. Point prompts recover missing thin structures. We use surface points $P_i$ from the observed mesh and observed masks $M_{iv}$ as the observation references below.

\subsubsection{Shell Image Construction}
\label{sec:supp_completion_shell}
We construct shell images that contain the object with occlusions removed, providing multi-view inputs for mesh generation.

\paragraph{Shell view directions.}
We choose shell views that span the observed directions.
Starting from the view with the highest observation score, farthest point sampling (FPS) repeatedly adds the direction with the largest minimum angular distance to the selected directions.

\paragraph{Shell view distances.}
We choose the camera distance to contain the object while limiting magnification relative to the observations:
\begin{equation}
d_v=\max\!\left(d_{0v},\min(d_{\mathrm{photo},v},d_{\mathrm{res},v})\right).
\label{eq:supp-completion-distance}
\end{equation}
Here $d_{0v}$ is the minimum distance that contains the observed points and relevant instance-label geometry, and $d_{\mathrm{photo},v}$ is the median camera distance of nearby observed directions.
The magnification limit $d_{\mathrm{res},v}$ uses their distances and focal lengths, balancing framing against observed resolution (Fig.~\ref{fig:supp-a2-observation-shell}c).

\paragraph{Occluder removal and image selection.}
We remove occlusions and rendering artifacts to obtain shell images.
Among the objects connected to the target in the Structure Graph, we identify occluders by mesh depth, exclude their Gaussians, render the scene 3DGS, and apply Difix~\citep{wu2025difix3d}.
YOEO~\citep{zhu2026yoeo} removes remaining occlusions, with Structure Graph front-neighbor relations supplementing its target regions.
We choose between the results by object-region recovery and cross-view color agreement, and clean residual occluder traces.
Views with insufficient observation support or large remaining occlusions are excluded (Fig.~\ref{fig:supp-a2-observation-shell}d).

\subsubsection{Mesh Initialization}
\label{sec:supp_completion_initialization}
We generate a complete object mesh and fit it to the observations, filling unseen regions while remaining faithful to the seen part.

\paragraph{Generation view selection.}
We select generation inputs by their observation support and additional surface coverage.
Each shell view is scored by
\begin{equation}
q_v^{\mathrm{shell}}=\eta_v^{\mathrm{vis}}
(1-\eta_v^{\mathrm{unobs}})\min(1,r_v).
\label{eq:supp-completion-shell-quality}
\end{equation}
Here $\eta_v^{\mathrm{vis}}$ is the visible object fraction, $\eta_v^{\mathrm{unobs}}$ is the fraction of surfaces without input observations, and $r_v$ is the shell-to-input sampling-density ratio.
Starting from the highest-scoring view, we weight newly covered surface area by this score:
\begin{equation}
v_{k+1}=\operatorname*{arg\,max}_{v\notin\mathcal S_k}
q_v^{\mathrm{shell}}\!
\sum_{f\in\mathcal F_v\setminus\bigcup_{u\in\mathcal S_k}\mathcal F_u}a_f.
\label{eq:supp-completion-generation-views}
\end{equation}
$\mathcal S_k$ is the selected view set, $\mathcal F_v$ contains visible faces, and $a_f$ is face area.
We provide the images, masks, and pointmaps of six selected views to MV-SAM3D~\citep{li2026mvsam3d} (Fig.~\ref{fig:supp-a2-observation-shell}e).

\paragraph{Observation fitting.}
We fit the pose and axis-wise scale of the generated mesh $X_i$ to the observations.
After initialization with shell silhouettes, we optimize
\begin{equation}
\begin{gathered}
\mathcal L_{\mathrm{obs}}(X_i)=\lambda_p\mathcal L_{\mathrm{pts}}+\lambda_m\mathcal L_{\mathrm{mask}}+\lambda_b\mathcal L_{\mathrm{boundary}},\\
\mathcal L_{\mathrm{pts}}=\frac1{|P_i|}\sum_{p\in P_i}\rho(d(p,X_i)),\quad
\mathcal L_{\mathrm{mask}}=\frac1{|\mathcal V_i|}\sum_{v\in\mathcal V_i}
\left[1-\operatorname{IoU}_{\Omega_{iv}}\!\left(\mathcal R_v(X_i),M_{iv}\right)\right].
\end{gathered}
\label{eq:supp-completion-observation}
\end{equation}
Here $d$ is the one-way point-to-mesh distance, $\rho$ is a robust penalty, $\mathcal R_v$ renders a silhouette, $\mathcal V_i$ contains fitting views, and the $\lambda$'s weight the terms.
The valid region $\Omega_{iv}$ excludes occluded pixels but still penalizes protrusion in front of other objects.
The boundary term uses bidirectional distances along contours supported by the real image (Fig.~\ref{fig:supp-a2-observation-shell}f).

\paragraph{Fit verification and regeneration.}
We reject generated meshes inconsistent with the observations and regenerate them when needed.
We check silhouette agreement, missed observed surfaces, excessive size, and erroneous occlusion of neighboring objects.
Size verification also references the initial label geometry.
Failed fits trigger a new seed or an expanded set of up to twelve views; generation, fitting, and verification run for at most three rounds, including the initial generation.

\paragraph{Repeated-instance sharing.}
We share meshes across repeated instances to compensate for partial observations.
Within each label, DINOv2~\citep{oquab2024dinov2} patch features and color distributions form candidates, and observation fitting verifies their shape and size.
Verified instances share the mesh and scale of the best-observed member, with poses fitted individually.

\subsubsection{Context-aware Mesh Refinement}
\label{sec:supp_completion_refinement}
We refine pose and geometry under Structure Graph contact and support relations while preserving observation fidelity, then address remaining instability through physics verification.

\begin{figure}[t]
\centering
\includegraphics[width=0.5\linewidth]{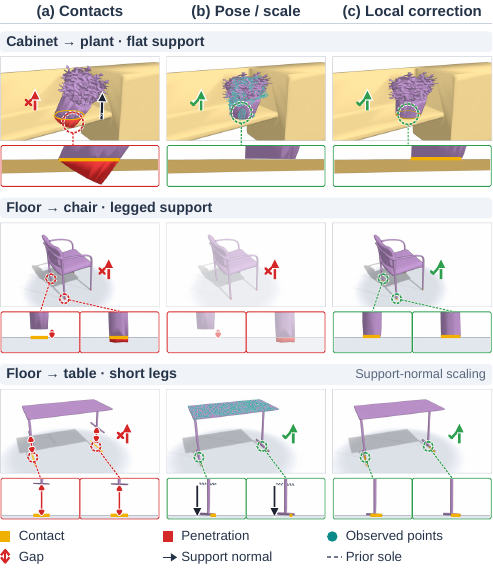}
\caption{\textbf{Structure-Graph-guided geometric refinement.} Rows show flat support, legged support, and short generated legs. (a) Relations and geometry define contact constraints. (b) Observation fitting adjusts pose and scale; the faded chair is unchanged here. (c) Local correction refines the contacts. Purple denotes meshes, blue-green observed points, yellow contacts, and red gaps or penetration.}
\label{fig:supp-a2-sg-refinement}
\end{figure}

\begin{figure}[t]
\centering
\includegraphics[width=0.5\linewidth]{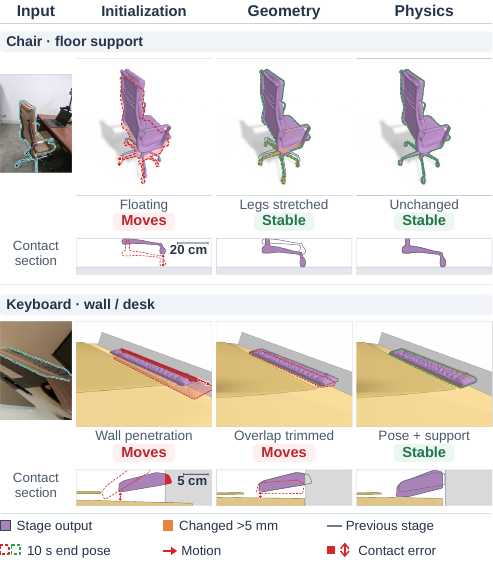}
\caption{\textbf{Geometric correction and physics verification.} Purple shows each stage's mesh; orange marks changes exceeding 5\,mm from the previous mesh (gray outline). Dashed outlines show the 10\,s end pose relative to the support. Moves/Stable uses absolute-motion Stable@5. Contact sections share a plane and scale within each row; the keyboard section uses its convex hull.}
\label{fig:supp-a2-stagewise-results}
\end{figure}

\paragraph{From Structure Graph relations to geometric constraints.}
We turn Structure Graph relations into contact and non-penetration constraints for scene-consistent placement.
The Structure Graph specifies object pairs and contact types; their meshes provide contact regions, normals, and gaps.
Processing supporting parents first, we fit pose and axis-wise scale $\theta_i$ with
\begin{equation}
\mathcal L_{\mathrm{fit}}(\theta_i)=\mathcal L_{\mathrm{obs}}(T_{\theta_i}X_i)+\lambda_c\sum_{e\in\mathcal E_i}h_\delta(g_e(\theta_i)-\epsilon)+\lambda_n\sum_{k\in\mathcal N_i}h_\delta([\pi_k(\theta_i)]_+).
\label{eq:supp-completion-contact}
\end{equation}
Here $\mathcal E_i$ contains Structure Graph contacts, $g_e$ is their gap, $\epsilon$ is contact clearance, and $\pi_k$ is signed penetration into a nearby constraint plane $k\in\mathcal N_i$.
$h_\delta$ is a Huber penalty and $[\cdot]_+$ denotes the positive part.
After full fitting, we align the contact normal and refit the remaining degrees of freedom, keeping observation terms active in both steps.

\paragraph{Observation-based candidate selection.}
We select contact-consistent corrections that best preserve the observations, assessing observed points and silhouettes jointly:
\begin{equation}
E_{\mathrm{obs}}^{\mathrm{geom}}(X_i)=\tfrac12F_{2\mathrm{cm}}(X_i)+\tfrac14(1-J_i^{\mathrm{inst}})+\tfrac14(1-J_i^{\mathrm{cov}}).
\label{eq:supp-completion-geometric-selection}
\end{equation}
$F_\tau$ is the fraction of observed points farther than $\tau$ from the mesh; $J_i^{\mathrm{inst}}$ and $J_i^{\mathrm{cov}}$ are mean silhouette IoUs over instance views and additional coverage views.
Similar errors favor smaller changes, while large disagreement indicates the need for regeneration.

\paragraph{Observation-anchored local correction.}
We locally correct support geometry while limiting changes to observed shape and position.
For a unit support normal $n$, reference point $a$, and scale $s$, we apply
\begin{equation}
T_{n,a,s}(x)=x+(s-1)nn^{\mathsf T}(x-a)
\label{eq:supp-completion-local}
\end{equation}
to the relevant part.
The reference plane $n^{\mathsf T}(x-a)=0$ and tangential coordinates remain fixed.
Placing this plane near the observed part or leg tops allows support extension with limited change above it.
We flatten contact regions and remove residual penetration while preserving the generated shape as much as possible (Fig.~\ref{fig:supp-a2-sg-refinement}).

\paragraph{Physics verification and candidate selection.}
We check remaining instability in simulation and correct pose and support regions.
The stability score averages translation $\Delta t_i$ and rotation $\Delta\theta_i$ tests across multiple thresholds:
\begin{equation}
G_i=\frac1{|\mathcal T|}\sum_{(d,r)\in\mathcal T}
\mathbf1[\Delta t_i<d\ \land\ \Delta\theta_i<r].
\label{eq:supp-completion-stability}
\end{equation}
$\mathcal T$ is the set of translation--rotation threshold pairs.
Candidates must clear collisions and improve the target's stability without reducing the combined stability of its Structure Graph relatives.
Among valid candidates $\mathcal C_i$, we compare stability, observed-point fidelity, and change magnitude $\Delta_i$ in this order:
\begin{equation}
c_i^*=\operatorname*{arg\,max}^{\mathrm{lex}}_{c\in\mathcal C_i}
\left(G_i(c),-F_{2\mathrm{cm}}(X_i(c)),-\Delta_i(c)\right).
\label{eq:supp-completion-physics}
\end{equation}
When no further improvement is available, we retain the state with the highest scene-mean $G$.
Physics checks follow the fixed/movable assignments from the Structure Graph (Sec.~\ref{sec:supp_sg}).
Fig.~\ref{fig:supp-a2-stagewise-results} shows geometric correction of the chair and additional physics-guided correction of the keyboard.

\begin{figure*}[t]
\centering
\includegraphics[width=\linewidth]{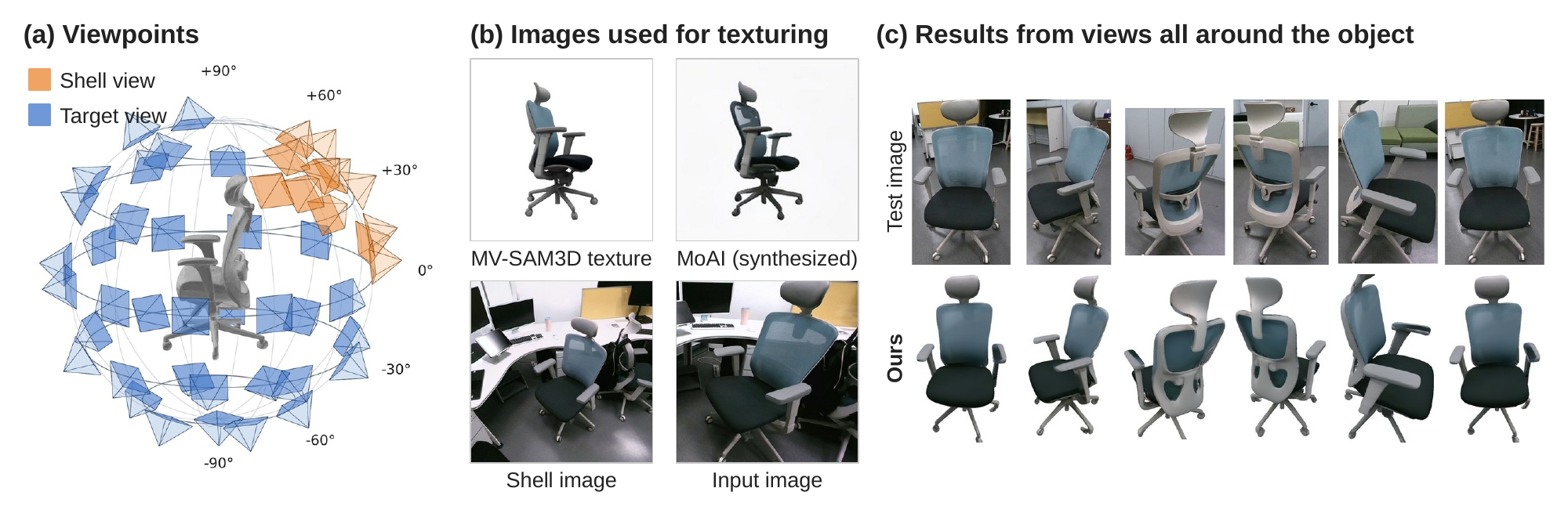}
\caption{\textbf{Instance-wise texturing of a chair.} (a) Shell views cover only the observed directions; target views are the cells of a 30$^\circ$ spherical grid that no shell view covers. (b) At a target view, MoAI synthesizes an image from shell images and a rendering of the MV-SAM3D texture, and the Gaussians are fitted to the input, shell, and synthesized images. (c) Test images (top) and renderings of the textured object (bottom).}
\label{fig:supp_texturing}
\end{figure*}

\subsection{Instance-wise Texturing}
\label{sec:supp_texturing}
Fig.~\ref{fig:supp_texturing} illustrates the texturing of a single object, from the choice of target views to the final result.

\paragraph{Target viewpoints.}
Candidate directions form a fixed spherical grid whose poles point along gravity.
It consists of horizontal rings at elevations of $0^\circ$, $\pm30^\circ$, and $\pm60^\circ$, plus the two poles. On each ring, directions are spaced about 30$^\circ$ apart along the sphere, so that the grid covers the sphere uniformly.
A direction becomes a target view if no shell view lies within 30$^\circ$ of it.
As shown in Fig.~\ref{fig:supp_texturing}a, the shell views cluster around the observed directions, and the target views fill the rest of the sphere.
All target cameras look at the center of the shell.
To keep the target views at distances similar to the shell views, we fit an ellipsoid to the shell camera positions and place each target camera where its direction meets this ellipsoid. If the shell cameras do not lie close to an ellipsoid (a deviation above 0.25), we use instead a sphere whose radius is their median distance.
We also keep each target camera at least as far as the nearest shell camera, and far enough for the whole mesh to fit within 90\% of the image half-width.

\paragraph{Novel view synthesis.}
For each target view, MoAI~\citep{kwak2026moai} takes four reference images: the shell image in which the object appears largest, the two shell images nearest to the target, and a rendering of the texture generated by MV-SAM3D at the target. Instead of the geometry that MoAI predicts from the references, we provide pointmaps rendered from the refined mesh at the reference and target viewpoints. Since the generated rendering is plausible but not faithful to the observation, we scale the aggregated-attention weights on its tokens by $\lambda_A = 0.5$ while keeping those on the shell images at 1. The CLIP image embedding is taken from the shell image in which the object appears largest, and we use a classifier-free guidance scale of 3.5. Fig.~\ref{fig:supp_texturing}b compares the generated rendering with the synthesized image at the same view: the synthesized image keeps the shape of the mesh while taking its appearance from the real observations, \eg, the mesh pattern of the backrest.

\paragraph{Gaussian representation.}
As in prior mesh-bound Gaussian representations~\citep{guedon2024sugar,wen2024gomavatar}, we bind flat Gaussians to the faces of the refined mesh.
Before optimization, we subdivide the faces until their longest edges are at most 3\,cm and place one Gaussian on each resulting face.
Unlike methods that also optimize the mesh to fit the images, we keep the mesh fixed so that the geometry refined in Sec.~\ref{sec:supp_completion} is retained, and only let each Gaussian slide within its face and move slightly off the surface, by at most 2\,mm.
The colors are initialized from the texture generated by MV-SAM3D, and the view-dependent color is represented by spherical harmonics, whose degree starts at 0 and increases by one every 1{,}000 iterations up to 3.

\paragraph{Optimization.}
The Gaussians are fitted to the three kinds of images in Fig.~\ref{fig:supp_texturing}b, weighted by 2 for the input images, 1 for the shell images, and 0.5 for the synthesized images: the input images give the most faithful appearance but cover only part of the object, the shell images add clean views of the observed part, and the synthesized images supervise the unseen part. For each image, we minimize $0.8\,\mathcal{L}_1 + 0.2\,(1-\text{SSIM})$ within the object mask, together with a regularizer that keeps each Gaussian no larger than its face. We optimize for 10{,}000 iterations with Adam and exponentially decaying learning rates, rendering with 3DGUT~\citep{wu20253dgut}. During the first half of training, faces with large errors are further split into four, up to 400{,}000 Gaussians in total. Fig.~\ref{fig:supp_texturing}c shows the result against test images taken all around the object, including views far from any input image.

\section{Baseline Implementation Details}
\label{sec:supp_baselines}

All baselines receive all training images as input, and no test image is used in any input.
All methods share the same cameras: for ScanNet++, the provided COLMAP poses converted to the PINHOLE model, and for Seasoned Place, our SfM reconstruction rotated so that $+z$ points up.

\paragraph{HoloScene~\citep{xia2025holoscene}.}
We run the authors' code in its original stage order, with the configuration copied from the authors' ScanNet++ example (\texttt{67d702f2e8}).
HoloScene takes per-image instance masks as input, which we prepare following the ScanNet++ setting of the HoloScene paper.
For each image, we render the ground-truth instance mesh of ScanNet++ and, for every object visible in at least 200 pixels, refine its mask with SAM~3~\citep{carion2026sam3} prompted by the bounding box and the mask of its ground-truth region.
For Seasoned Place, we first transfer the ground-truth semantic mesh to the baseline coordinates by a Sim(3) transform and render the masks in the same way.
Since HoloScene assumes that every object rests on the floor or on another object under gravity, we merge objects attached to walls or ceilings, as well as doors and windows, into the background instance.
We do not provide the optional scene graph input, so the post-processing stage builds the support tree with its own rules.

\paragraph{SimRecon~\citep{xia2026simrecon}.}
The public code of SimRecon ends at scene graph generation, and the code for asset generation, placement, and scene assembly is not released, so we implement these stages ourselves.
Following the README, we render the scene with 2DGS~\citep{huang20242dgs} from the best viewpoint of each object found by active viewpoint optimization (AVO), and feed this image and the mask of the visible part to SAM~3D Objects~\citep{sam3dteam2025sam3d}.
The object pose starts from the one estimated by SAM~3D, with its distance to the camera rescaled by the 2DGS depth, and its rotation is then refined by the silhouette fitting of our mesh completion (Sec.~\ref{sec:supp_completion}).
For assembly, we take the lowest horizontal plane fitted by RANSAC to the 2DGS points as the floor, fix objects with the \textit{attached} relation in place, and drop objects with the \textit{support} relation one by one from the lowest, freezing each after it settles, with collision shapes from V-HACD.
Instance segmentation and 2DGS training use all images, but from semantic Gaussian training onward, which includes mask filtering and cross-view mask association, we use 960 evenly spaced images when a scene has more, due to the GPU memory and the 32-bit index limit of the mask association.
For a fair comparison, the scene graph is inferred with \texttt{GPT-6.1 Sol} instead of Qwen3-VL-8B-Thinking, with the prompts unchanged.

\paragraph{DecomVoxel~\citep{ni2026decomvoxel}.}
We run the two stages in the authors' README, \texttt{full\_pipeline} and \texttt{bg\_inpaint}, in sequence with the authors' ScanNet++ configuration (\texttt{sds\_config\_scannetpp.yaml}).
Like HoloScene, DecomVoxel takes instance masks as input, which we create with the same ground-truth mesh and SAM~3 procedure, but here objects attached to walls or ceilings, doors, and windows are all kept as objects.
We do not provide the optional inputs: object names (\texttt{object\_categories.json}), floor-object flags (\texttt{location\_modify.json}), and processing order (\texttt{scene\_graph.json}).
The condition image of each object, a completed view of the object generated from its renderings, is produced with \texttt{gpt-image-2.5-sunburst}.

\paragraph{Astra~\citep{openai2026gpt6astra}.}
We run Astra (\texttt{gpt-6-astra}, reasoning effort \texttt{xhigh}) as an autonomous agent in OpenAI Codex CLI v0.166.0, building each scene directly in Blender 3.3.1 through its Python API (\texttt{bpy}).
The agent receives the same undistorted RGB images and COLMAP cameras as the other methods.
Following OpenAI's guidelines for building scenes with Astra in Blender~\citep{openai_astra_blender}, Prompt~\ref{astra_prompt} specifies only the target outcome:
(i) renders through the input cameras that match the photos,
(ii) one named, fully modeled Blender object per physical object, including unobserved sides, and
(iii) a scene that is stable under gravity and kept in the input camera frame.
The agent then runs without any human intervention or time limit, deciding on its own when the scene is complete.
For evaluation, each Blender object is imported into Isaac Sim as one rigid body, with its rigid-body type and mass read from the saved \texttt{.blend} file and its procedural materials baked into image textures for rendering.
Rigid-body constraints between physically separate objects (\eg, a chair fixed to a desk) are discarded.

\begin{promptbox}[label=astra_prompt]{Astra Prompt}
\begin{Verbatim}[breaklines, breaksymbolleft={}, fontsize=\footnotesize]
The goal is to generate a photorealistic, interactable, physically stable, simulation-ready scene with accurate geometry from the given RGB input stream:
1. Renders through the input cameras must match the photos as closely as possible.
2. Each object must be individually interactable: one Blender object per physical object, named after what it is, and fully modeled, including sides that are not visible in the photos.
3. The scene must be stable under gravity physics.

You can use Blender. Build every model with bpy, the way a 3D artist would. The images come with camera poses.

Run Blender as:
<BLENDER> -b --python <script.py>

Inputs: undistorted photos (inputs/rgb/) and COLMAP cameras (inputs/cameras.json: pinhole K and OpenCV world-to-camera per image).

Stay inside this folder. Do not touch other files or other users' processes. Keep this folder under 30 GB.

Done means:
- work/final.blend and exports/final.glb exist
- The scene stays in the camera world, not recentered or rescaled.

Don't stop at the first version or pause for review; keep going until the scene is complete. Save and export early and keep work/final.blend and exports/final.glb updated as you go.
\end{Verbatim}
\end{promptbox}

\section{Seasoned Place Dataset}
\label{supp:seasoned}

Seasoned Place~\citep{anonymous2026seasoned} is a real-world benchmark of spatial understanding for robots that operate in one place for a long time and learn how the activities of its users change the arrangement of objects.
It records the same real rooms over weeks in chronologically ordered sessions, with persistent identities, per-session 6DoF poses, and complete meshes of all objects, and annotates each object change with the activity that caused it.

\paragraph{Places, sessions, and events.}
The benchmark covers two real rooms: an office of 55\,m$^2$ with frequent daily activities and many small objects, and a shared conference room of 68\,m$^2$ with weekly meetings and larger furniture changes.
User activities, called events (\eg, meals, meetings, and cleanup), are performed according to scripted schedules over 6 weeks in the office and 11 weeks in the conference room.
Each session captures the place at one time point after one or more events, giving 180 chronologically ordered sessions in total (119 in the office and 61 in the conference room), 362 object instances (251 and 111), and about 5{,}500 object changes across 15 event types.

\paragraph{Sensors.}
Each session is captured with a hand-carried rig holding an Intel RealSense D455 RGB-D camera ($1280\times720$, 30\,Hz) and an Ouster OS1-64 LiDAR ($64\times1024$, 10\,Hz), each with an IMU, on a shared clock. Each session has three different trajectories, for reconstruction, mapping, and SLAM; the reconstruction trajectory is reserved for constructing the ground truth.

\paragraph{Ground truth.}
For each session, the benchmark provides the camera trajectory and a semantic map that lists every object in the room with a persistent ID, a label, a 6DoF pose, and a complete mesh.
Most object meshes are reconstructed from separate scans of each object.
Between consecutive sessions, every change of an object, whether it is added, removed, moved, or changed in state, is recorded together with the events that caused it.

\paragraph{Tasks.}
The benchmark defines two groups of tasks.
Conventional tasks evaluate a single session or a pair of sessions: semantic mapping and SLAM, and object association and change estimation across two sessions.
Seasoned tasks additionally give the history of the place and evaluate mapping the current session, predicting where unobserved objects are, and inferring which events happened between sessions.

\section{Evaluation Details}
\label{sec:supp_eval}

\subsection{Datasets}
\label{sec:supp_datasets}

\paragraph{ScanNet++.}
We use 8 scenes of ScanNet++~\citep{yeshwanth2023scannetpp} that cover multi-room, single-room, and office environments.
For each scene, the undistorted DSLR training images ($1752\times1168$) are used as input, and the held-out DSLR test images are used for appearance evaluation.
The original instance annotations miss many objects, and their oriented bounding boxes (OBBs) are often fitted to the partially scanned mesh, so that they cover only the observed part of an object.
We therefore augment the annotations as follows: (1) we refit the OBB of each original instance to the full extent of the object, (2) we add OBBs for unannotated objects by inspecting the images, and (3) we remove only the instances labeled \textit{remove}, which mark segments to be discarded, and duplicate instances that annotate the same object twice.
All boxes are created manually, independently of our method, and we will release the augmented annotations.
Walls, floors, ceilings, and other structural elements such as \textit{false ceiling} are treated as background and excluded from the ground-truth objects.
For simulation, we also label each ground-truth object as fixed or movable.
Table~\ref{tab:supp_datasets} lists the resulting numbers of ground-truth objects.

\begin{table}[!ht]
\centering
\footnotesize
\begin{minipage}[t]{0.52\textwidth}
\centering
\caption{Scenes used in our experiments. GT objects of ScanNet++ are counted on the augmented annotations.}
\label{tab:supp_datasets}
\begin{tabular*}{\linewidth}{@{\extracolsep{\fill}}llccc}
\toprule
Category & Scene ID & \makecell{\# Input\\images} & \makecell{\# Test\\views} & \makecell{\# GT\\objects} \\
\midrule
\multicolumn{5}{l}{\textit{ScanNet++}} \\
Multi-room & \texttt{95d525fbfd} & 2234 & 31 & 199 \\
 & \texttt{2a1b555966} & 3428 & 57 & 161 \\
 & \texttt{fb893ffaf3} & 4202 & 61 & 180 \\
Single-room & \texttt{f2e6c43543} & 3912 & 30 & 194 \\
 & \texttt{7357c3702a} & 922 & 31 & 57 \\
 & \texttt{216b9e55e8} & 2812 & 20 & 164 \\
Office & \texttt{99eae0b1f8} & 1379 & 21 & 94 \\
 & \texttt{791a5c253d} & 1593 & 17 & 73 \\
\midrule
\multicolumn{5}{l}{\textit{Seasoned Place}} \\
Office & \texttt{942\_d01e01} & 3291 & 50 & 158 \\
Conference room & \texttt{506\_w04e01} & 1658 & 50 & 102 \\
\bottomrule
\end{tabular*}
\end{minipage}\hfill
\begin{minipage}[t]{0.46\textwidth}
\centering
\caption{Test sequences for the rearrangement test, with the numbers of ground-truth objects moved and removed relative to the target sequence.}
\label{tab:supp_rearrange}
\begin{tabular}{llcc}
\toprule
Target & Test sequence & \# Moved & \# Removed \\
\midrule
\multirow{10}{*}{\texttt{942\_d01e01}}
 & \texttt{942\_d00e01} & 26 & 16 \\
 & \texttt{942\_d01e10} & 34 & 18 \\
 & \texttt{942\_d02e01} & 47 & 5 \\
 & \texttt{942\_d02e02} & 49 & 5 \\
 & \texttt{942\_d02e07} & 58 & 10 \\
 & \texttt{942\_d02e09} & 60 & 10 \\
 & \texttt{942\_d02e10} & 49 & 21 \\
 & \texttt{942\_d07e10} & 66 & 21 \\
 & \texttt{942\_d08e10} & 66 & 21 \\
 & \texttt{942\_d10e10} & 66 & 21 \\
\midrule
\multirow{5}{*}{\texttt{506\_w04e01}}
 & \texttt{506\_w01e02} & 51 & 1 \\
 & \texttt{506\_w05e01} & 52 & 0 \\
 & \texttt{506\_w06e01} & 52 & 0 \\
 & \texttt{506\_w07e02} & 51 & 1 \\
 & \texttt{506\_w08e01} & 51 & 1 \\
\bottomrule
\end{tabular}
\end{minipage}
\end{table}

\paragraph{Seasoned Place.}
We use both places of Seasoned Place~\citep{anonymous2026seasoned}, an office (942) and a conference room (506), each captured repeatedly over time with an Intel RealSense D455; we use the undistorted color frames ($1280\times720$). Sequences are named by place, time, and event; for example, \texttt{942\_d01e01} is day 1, event 1 of place 942, and \texttt{506\_w04e01} is week 4, event 1 of place 506.
As for ScanNet++, each ground-truth object is labeled as fixed or movable for simulation.
For each place, we reconstruct from one target sequence and evaluate appearance at 50 held-out views (Table~\ref{tab:supp_datasets}).
For the rearrangement test, we use other sequences of each place as test sequences, 10 for 942 and 5 for 506 (Table~\ref{tab:supp_rearrange}). Each reconstructed object is moved to the tracked pose of its matched ground-truth object in the test sequence; objects whose matched ground-truth object is absent are removed, and unmatched objects stay in place. The same rule is applied to all methods.

\subsection{Evaluation Protocol}
\label{sec:supp_protocol}

\paragraph{Simulation.}
We evaluate each reconstructed scene in two states: A, the scene as reconstructed, and S, the scene after 10\,s of simulation from A.
We simulate in Isaac Sim with GPU PhysX at 60\,Hz, with stabilization enabled and a maximum depenetration velocity of 0.1\,m/s.
Physical properties not provided by a method are set to a static and dynamic friction of 0.5, a restitution of 0, and a density of 500\,kg/m$^3$.
The background is always fixed, and each matched object is set to fixed or movable by the label of its matched ground-truth object (Sec.~\ref{sec:supp_datasets}).
Unmatched objects keep the status given by the method, and are movable if the method gives none.
Movable objects use SDF collision (resolution 256), and fixed objects and the background use triangle-mesh collision.
Stable@$d$ is the percentage of movable objects that move less than $d$\,cm and rotate less than $d^\circ$ from A to S.
SimRecon assembles its scene by dropping objects under gravity (Sec.~\ref{sec:supp_baselines}), so we take its scene before this assembly as A, and S as the scene after the assembly and the 10\,s simulation.
In the rearrangement test, this assembly, computed in the target sequence, is skipped, and SimRecon is simulated from the moved poses like the other methods.

\paragraph{Scene geometry.}
We compare the reconstructed surface with the seen part of the ground-truth surface, defined as the faces visible from the front in at least 10 training images, with occlusion computed on the full ground-truth scene mesh. Both surfaces are sampled uniformly by area at 10{,}000 points/m$^2$ (about 1\,cm spacing) with a fixed seed.
Completeness is the mean distance from the seen ground-truth points to the reconstruction, and for a threshold $\tau$, recall is the fraction of the seen ground-truth points within $\tau$ of the reconstruction, precision is the fraction of the reconstructed points within $\tau$ of the full ground-truth mesh, and F@$\tau$ is their harmonic mean.

\paragraph{Scene appearance.}
All methods are rendered in Isaac Sim from the same test cameras, at half the input resolution ($876\times584$ for ScanNet++ and $640\times360$ for Seasoned Place). 3DGS-based methods (\algoname{} and HoloScene) are rendered as 3DGS particle fields without tone mapping, mesh-based methods (SimRecon and DecomVoxel) as meshes with emissive colors, and Astra as meshes whose Blender materials are baked into textures.
Uncovered pixels are filled with black, or with the mean training-image color for SimRecon.

\paragraph{Instance matching.}
We match predicted and ground-truth objects one-to-one with the Hungarian algorithm, where a match is valid only if the IoU of their axis-aligned bounding boxes exceeds 0.1 and their labels agree.
Label agreement is judged by an LLM (\texttt{GPT-6.1 Sol}) in two stages: a lenient judgment, which accepts synonyms, hypernyms, and part--whole relations (\eg, door and door frame), decides whether a pair can be matched, and a strict judgment, which accepts only the same kind of object, sets the priority among the eligible pairs.
The same matches are used for stability, instance completion, and rearrangement.

\paragraph{Instance completion.}
On Seasoned Place, each matched object is compared with the complete ground-truth mesh of its counterpart, whose faces are split into seen and unseen parts by the criterion above.
Both meshes are sampled at 100{,}000 points/m$^2$ (about 3\,mm spacing), and the reconstructed object is aligned to the ground truth by ICP on the \emph{seen part} only, using up to 30{,}000 points per side, so that errors in the unseen part are not absorbed by the alignment.
Recall is computed separately on the seen and unseen parts, and F-score and Chamfer distance on the whole object.
For appearance, we use the ground-truth photographs in the dataset, taken all around each object with the object alone at the center, 30 views per object at $640\times360$.
For the ground-truth test images, we keep the pixels inside the object mask and set the background to white.
Each reconstructed object is rendered alone at its aligned pose on a white background with the camera of each test view, and PSNR, SSIM, and LPIPS are computed over the whole image, so that shape errors also affect the appearance scores.
All metrics are averaged over the matched objects in each scene.

\paragraph{Rearrangement.}
For each test sequence, the objects are moved as described in Sec.~\ref{sec:supp_datasets}, and the rearranged scene is simulated for 10\,s from the moved poses.
The geometry is evaluated against the ground-truth mesh of the test sequence, whose seen part is determined from the training images of the test sequence, and the appearance against the 50 test images of the test sequence.
Results are averaged over the test sequences of each target sequence.

\section{Additional Results}
\label{sec:supp_results}

\begin{table*}[!t]
\centering
\footnotesize
\setlength{\tabcolsep}{3pt}
\caption{Runtime (h:mm), number of object instances in the final scene, and API cost (USD) for each method. The cost is computed from the token counts of each call at standard rates, and HoloScene uses no paid API. Scenes are sorted by the number of our instances. $^\dagger$: Seasoned Place scenes; the others are from ScanNet++. $^\ast$: Astra authors the scene through API calls to a VLM agent, so its runtime is not GPU computation, and its instances include structural elements, as it builds walls and ceilings from separate tiles and blocks.}
\label{tab:supp_runtime_baselines}
\begin{tabular*}{\linewidth}{@{\extracolsep{\fill}}lcccccccccccccc@{}}
\toprule
& \multicolumn{2}{c}{HoloScene} & \multicolumn{3}{c}{SimRecon} & \multicolumn{3}{c}{DecomVoxel} & \multicolumn{3}{c}{Astra$^\ast$} & \multicolumn{3}{c}{Ours} \\
\cmidrule(lr){2-3} \cmidrule(lr){4-6} \cmidrule(lr){7-9} \cmidrule(lr){10-12} \cmidrule(lr){13-15}
Scene & Time & \# Inst. & Time & \# Inst. & Cost & Time & \# Inst. & Cost & Time & \# Inst. & Cost & Time & \# Inst. & Cost \\
\midrule
\texttt{7357c3702a} & 16:53 & 21 & 2:40 & 11 & 0.16 & 11:13 & 32 & 2.43 & 0:52 & 67 & 11.58 & 9:35 & 40 & 4.93 \\
\texttt{791a5c253d} & 17:27 & 29 & 2:52 & 22 & 0.18 & 16:40 & 60 & 4.56 & 0:36 & 199 & 14.12 & 12:53 & 63 & 10.32 \\
\texttt{99eae0b1f8} & 21:56 & 30 & 4:24 & 20 & 0.18 & 25:19 & 70 & 5.32 & 0:36 & 124 & 18.31 & 14:27 & 68 & 9.77 \\
\texttt{506\_w04e01$^\dagger$} & 35:43 & 66 & 3:02 & 24 & 0.13 & 22:16 & 82 & 5.89 & 0:49 & 190 & 21.95 & 17:12 & 100 & 13.65 \\
\texttt{2a1b555966} & 45:38 & 79 & 3:11 & 32 & 0.21 & 31:10 & 116 & 8.96 & 0:53 & 198 & 22.98 & 20:02 & 107 & 14.49 \\
\texttt{216b9e55e8} & 60:36 & 93 & 4:35 & 30 & 0.24 & 27:10 & 99 & 7.59 & 0:48 & 199 & 20.70 & 21:37 & 108 & 14.07 \\
\texttt{942\_d01e01$^\dagger$} & 76:52 & 129 & 3:20 & 58 & 0.19 & 30:51 & 110 & 7.90 & 1:25 & 204 & 17.29 & 30:30 & 152 & 17.47 \\
\texttt{fb893ffaf3} & 50:28 & 81 & 3:40 & 27 & 0.22 & 32:49 & 112 & 8.50 & 1:08 & 188 & 17.64 & 29:45 & 153 & 23.02 \\
\texttt{f2e6c43543} & 58:01 & 100 & 4:11 & 38 & 0.22 & 40:46 & 126 & 9.57 & 1:00 & 220 & 15.46 & 30:11 & 160 & 19.33 \\
\texttt{95d525fbfd} & 61:53 & 110 & 2:48 & 39 & 0.24 & 37:24 & 145 & 11.01 & 1:02 & 201 & 32.29 & 29:25 & 175 & 25.41 \\
\midrule
Mean & 44:33 & 74 & 3:28 & 30 & 0.20 & 27:34 & 95 & 7.17 & 0:55 & 179 & 19.23 & 21:34 & 113 & 15.25 \\
\bottomrule
\end{tabular*}
\end{table*}
\subsection{Runtime and API Cost}
\label{sec:supp_runtime}

All methods are run on the same type of cloud instance, each with a single NVIDIA L40S GPU (46\,GB), 16 vCPUs of an AMD EPYC 9374F, and 188\,GB of RAM.
Table~\ref{tab:supp_runtime_baselines} compares the runtime, the number of object instances in the final scene, and the API cost, excluding SfM.
Our runtime grows with the number of instances, since mesh completion and texturing run per instance and take about 9 minutes per instance on average.
Over all scenes, scene decomposition takes 24.2\% of our runtime, most of which is mesh and 3DGS reconstruction (14.4\%).
Instance-wise mesh completion takes 49.9\%, led by mesh initialization (26.0\%).
Instance-wise texturing takes the remaining 25.9\%.

The API cost is computed from the token counts of each call and the price of each model.
All our API calls are made in scene decomposition with \texttt{GPT-6.1 Sol}, at an average of \$15.25 per scene, or about \$0.135 per instance.
VLM merging accounts for 41\% of this cost, Structure Graph relations for 28\%, and physical properties for 26\%.
Among the baselines, SimRecon queries a VLM only for its scene graph, and DecomVoxel generates one condition image per object with an image generation model, while HoloScene uses no paid API.

\subsection{Per-Scene Qualitative Results}
\label{sec:supp_scene_results}

\begin{figure*}[p]
\centering
\includegraphics[height=0.9\textheight,width=\linewidth,keepaspectratio]{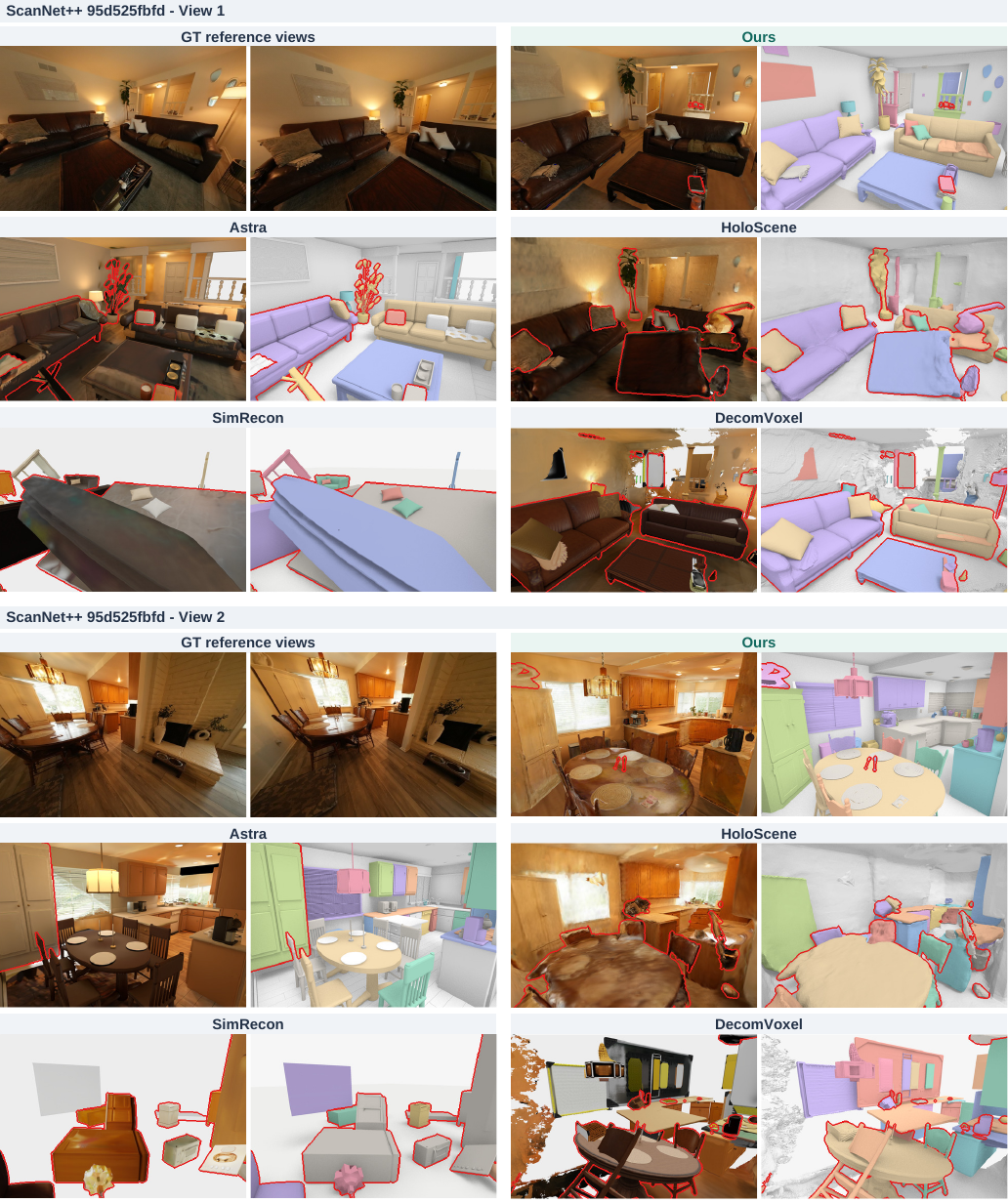}
\caption{\textbf{Scene-level qualitative results on ScanNet++} (\texttt{95d525fbfd}). Each figure shows two scene views, each with two nearby captured reference images. Method cards show rendered appearance (left) and meshes colored by instance (right) after the 10\,s simulation. Red outlines mark objects that move by more than 5\,cm or $5^\circ$ during the simulation.}
\label{fig:supp_scene_multiroom}
\end{figure*}

\begin{figure*}[p]
\centering
\includegraphics[height=0.9\textheight,width=\linewidth,keepaspectratio]{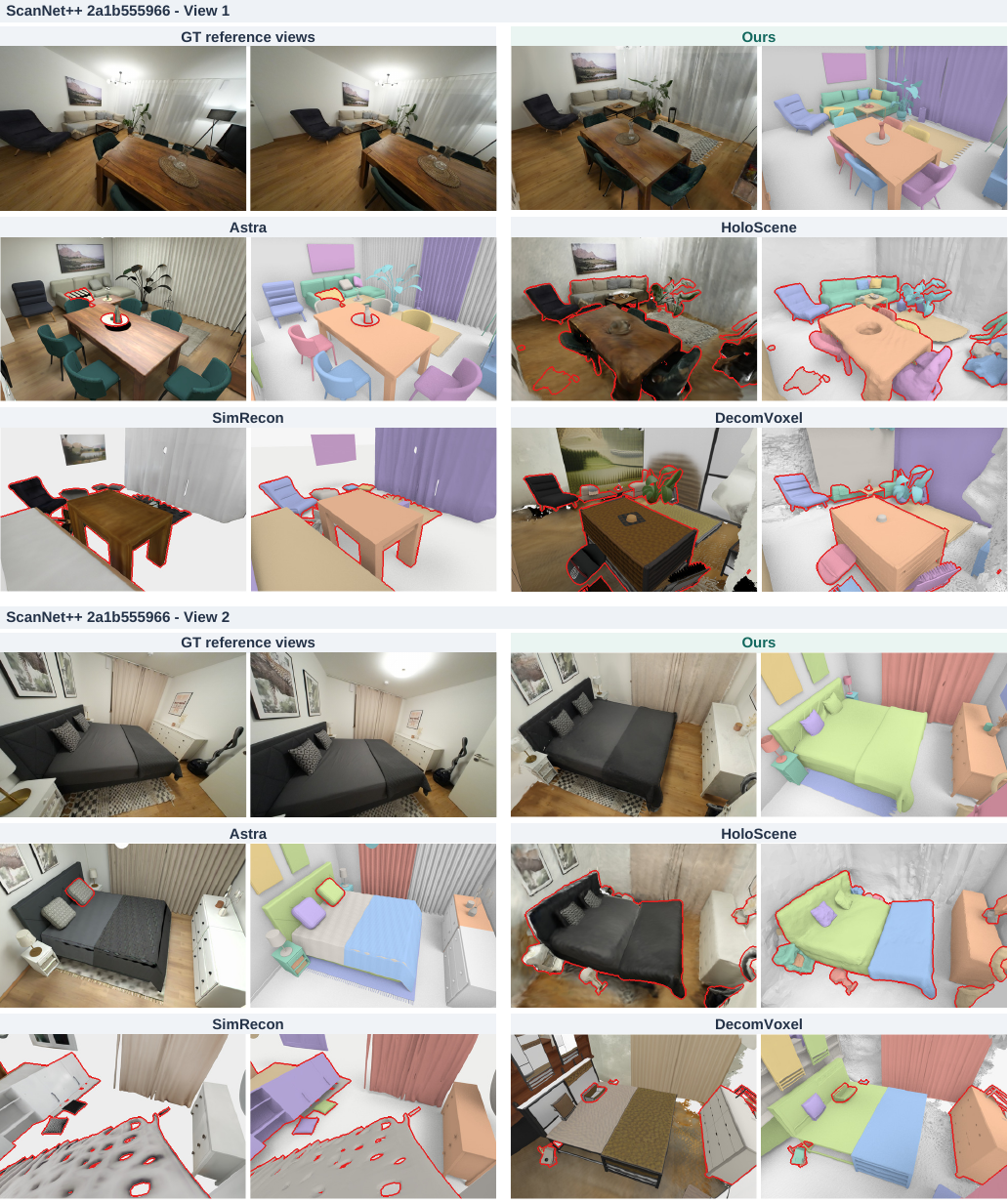}
\caption{\textbf{Scene-level qualitative results on ScanNet++} (\texttt{2a1b555966}). The layout and annotations follow Fig.~\ref{fig:supp_scene_multiroom}.}
\label{fig:supp_scene_multiroom_2}
\end{figure*}

\begin{figure*}[p]
\centering
\includegraphics[height=0.9\textheight,width=\linewidth,keepaspectratio]{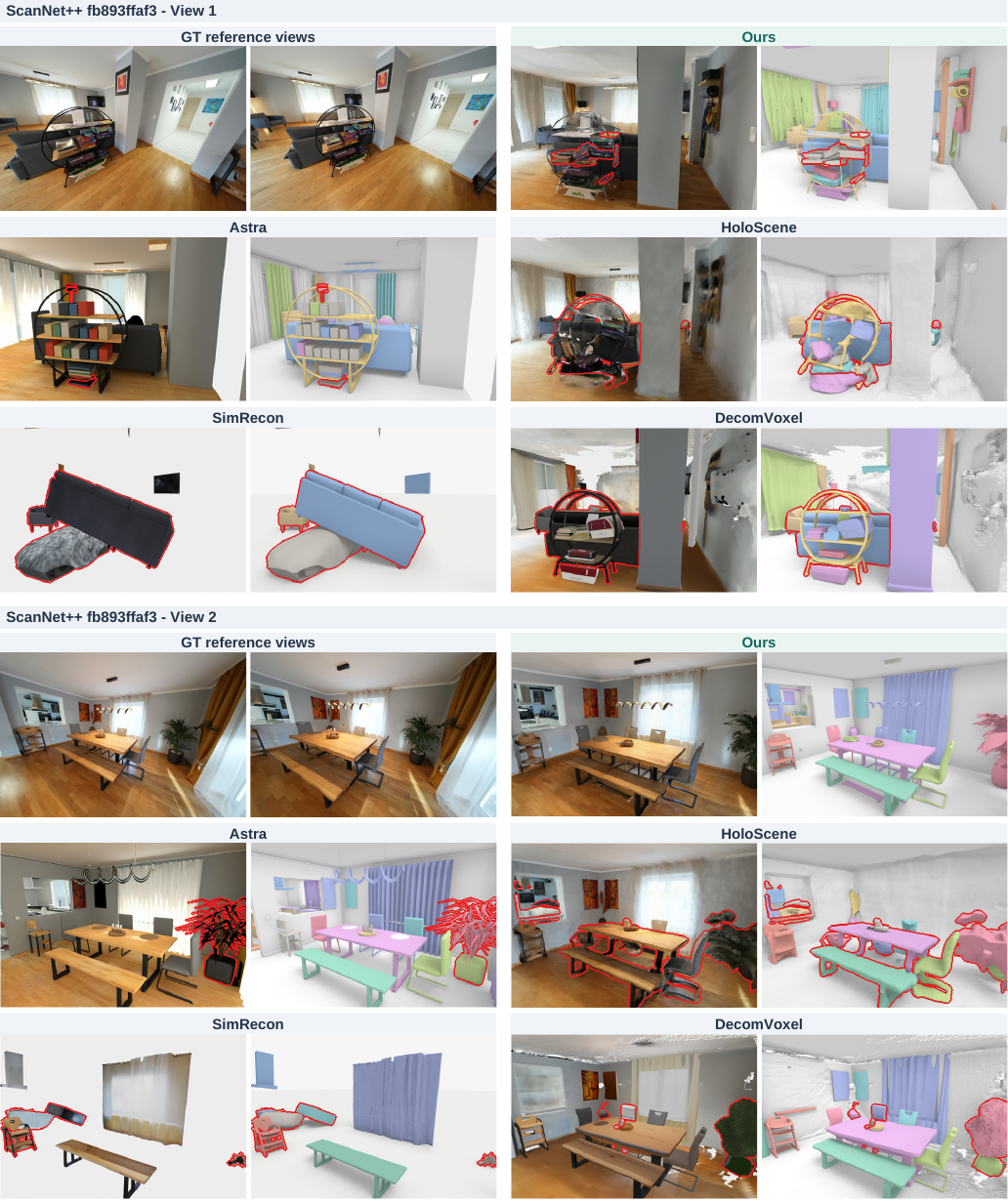}
\caption{\textbf{Scene-level qualitative results on ScanNet++} (\texttt{fb893ffaf3}). The layout and annotations follow Fig.~\ref{fig:supp_scene_multiroom}.}
\label{fig:supp_scene_multiroom_3}
\end{figure*}

\begin{figure*}[p]
\centering
\includegraphics[height=0.9\textheight,width=\linewidth,keepaspectratio]{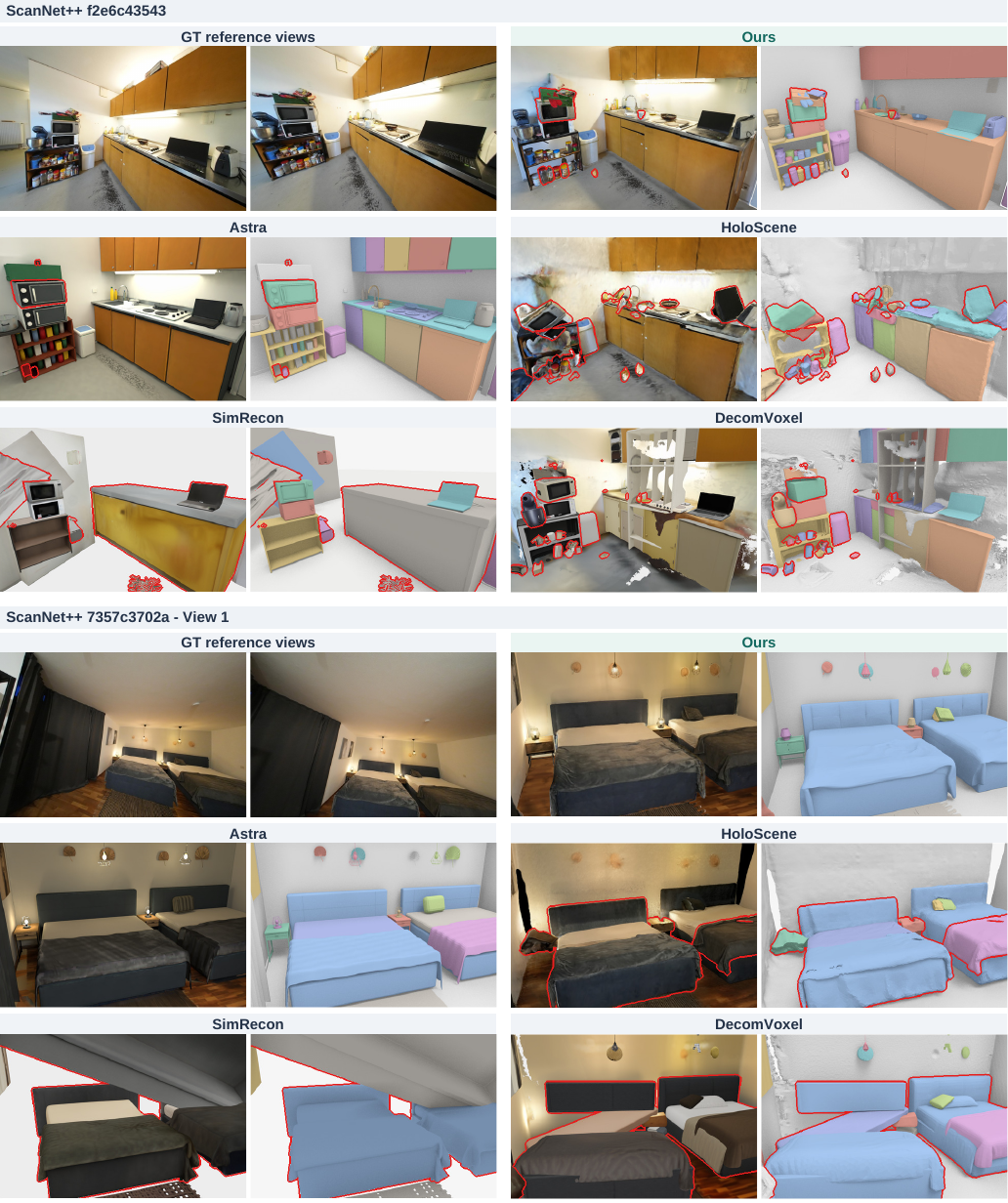}
\caption{\textbf{Scene-level qualitative results on ScanNet++} (\texttt{f2e6c43543}, \texttt{7357c3702a}). The layout and annotations follow Fig.~\ref{fig:supp_scene_multiroom}.}
\label{fig:supp_scene_singleroom}
\end{figure*}

\begin{figure*}[p]
\centering
\includegraphics[height=0.9\textheight,width=\linewidth,keepaspectratio]{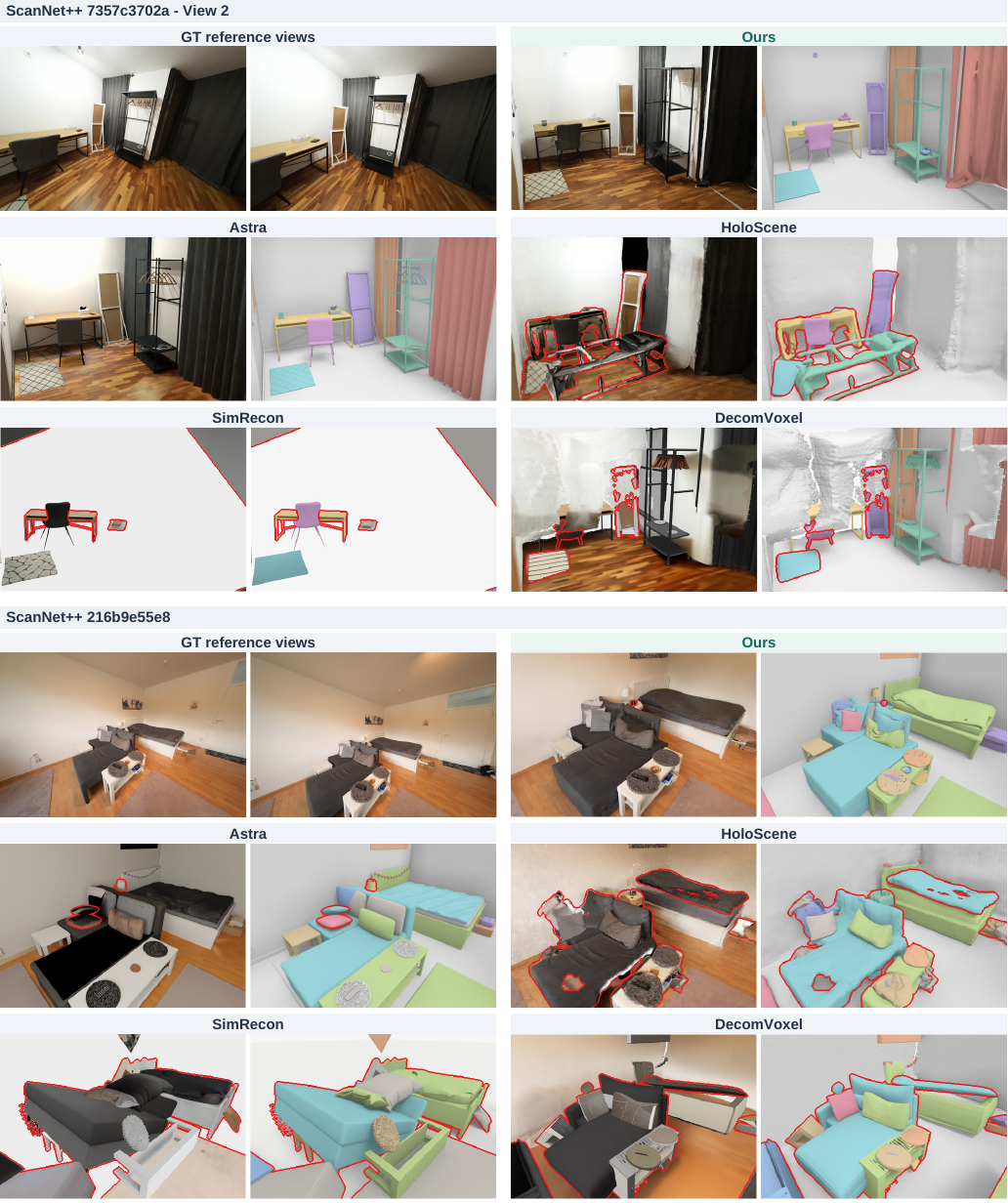}
\caption{\textbf{Scene-level qualitative results on ScanNet++} (\texttt{7357c3702a}, \texttt{216b9e55e8}). The layout and annotations follow Fig.~\ref{fig:supp_scene_multiroom}.}
\label{fig:supp_scene_singleroom_2}
\end{figure*}

\begin{figure*}[p]
\centering
\includegraphics[height=0.9\textheight,width=\linewidth,keepaspectratio]{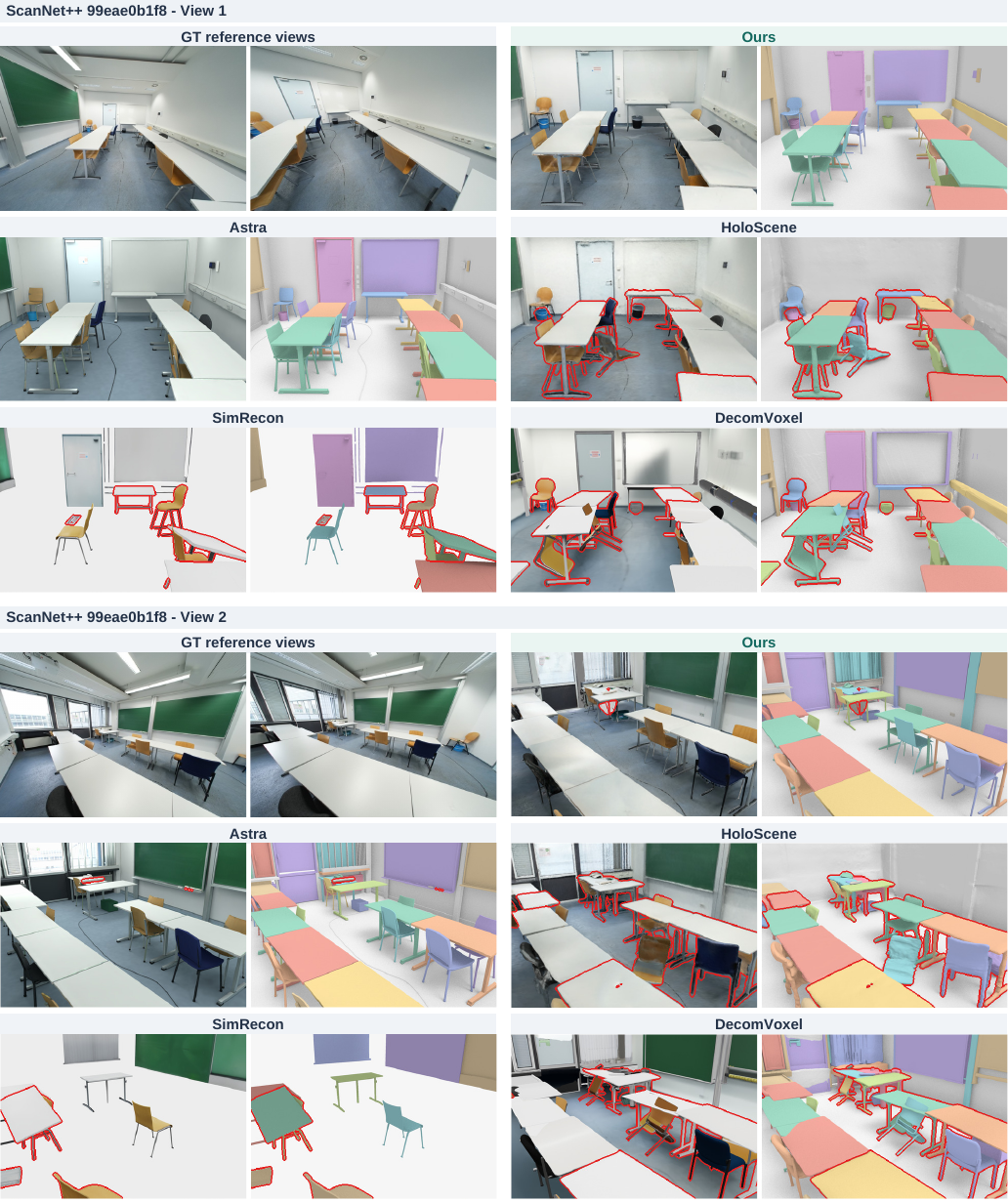}
\caption{\textbf{Scene-level qualitative results on ScanNet++} (\texttt{99eae0b1f8}). The layout and annotations follow Fig.~\ref{fig:supp_scene_multiroom}.}
\label{fig:supp_scene_singleroom_3}
\end{figure*}

\begin{figure*}[p]
\centering
\includegraphics[height=0.9\textheight,width=\linewidth,keepaspectratio]{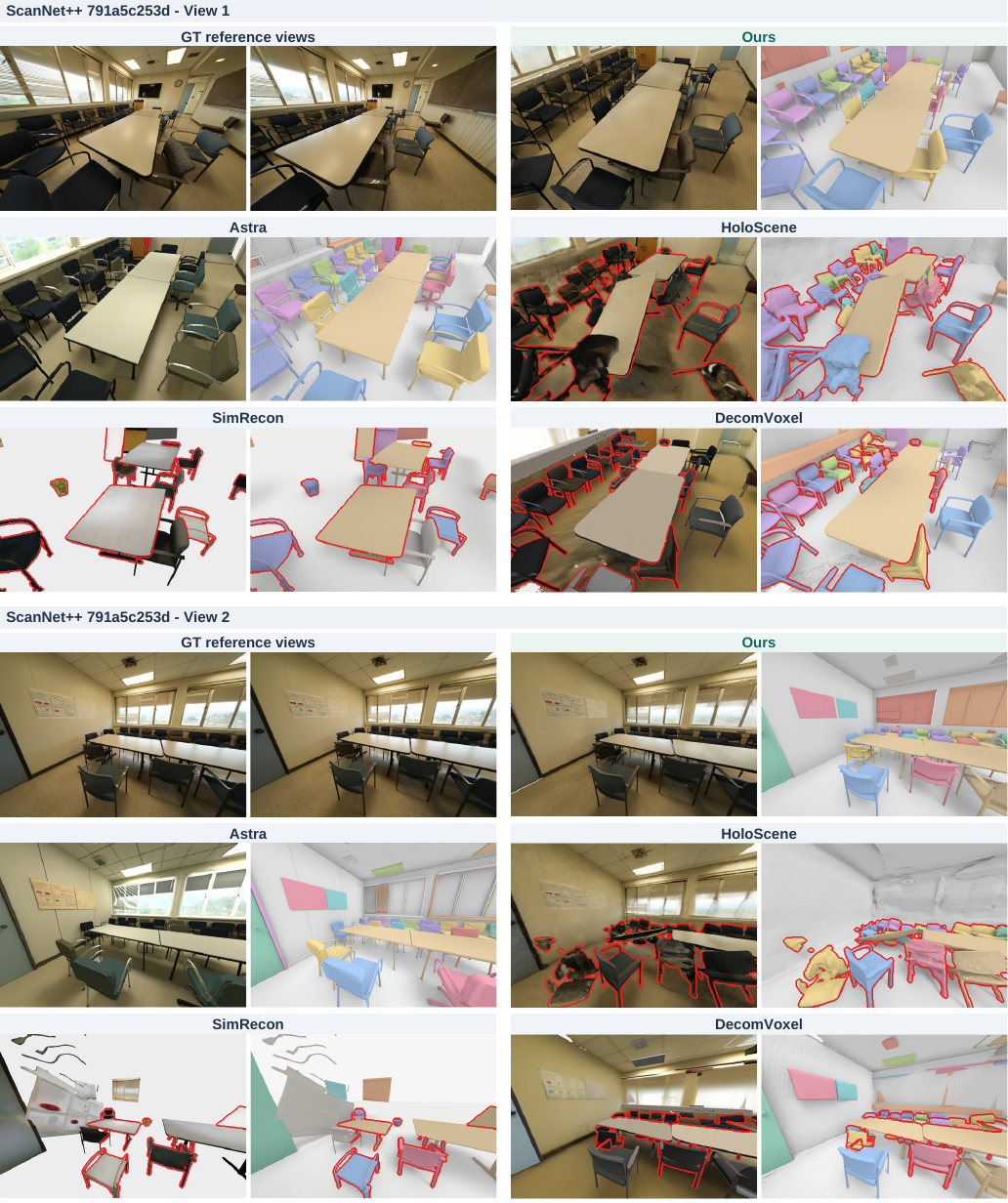}
\caption{\textbf{Scene-level qualitative results on ScanNet++} (\texttt{791a5c253d}). The layout and annotations follow Fig.~\ref{fig:supp_scene_multiroom}.}
\label{fig:supp_scene_office}
\end{figure*}

\begin{figure*}[p]
\centering
\includegraphics[height=0.9\textheight,width=\linewidth,keepaspectratio]{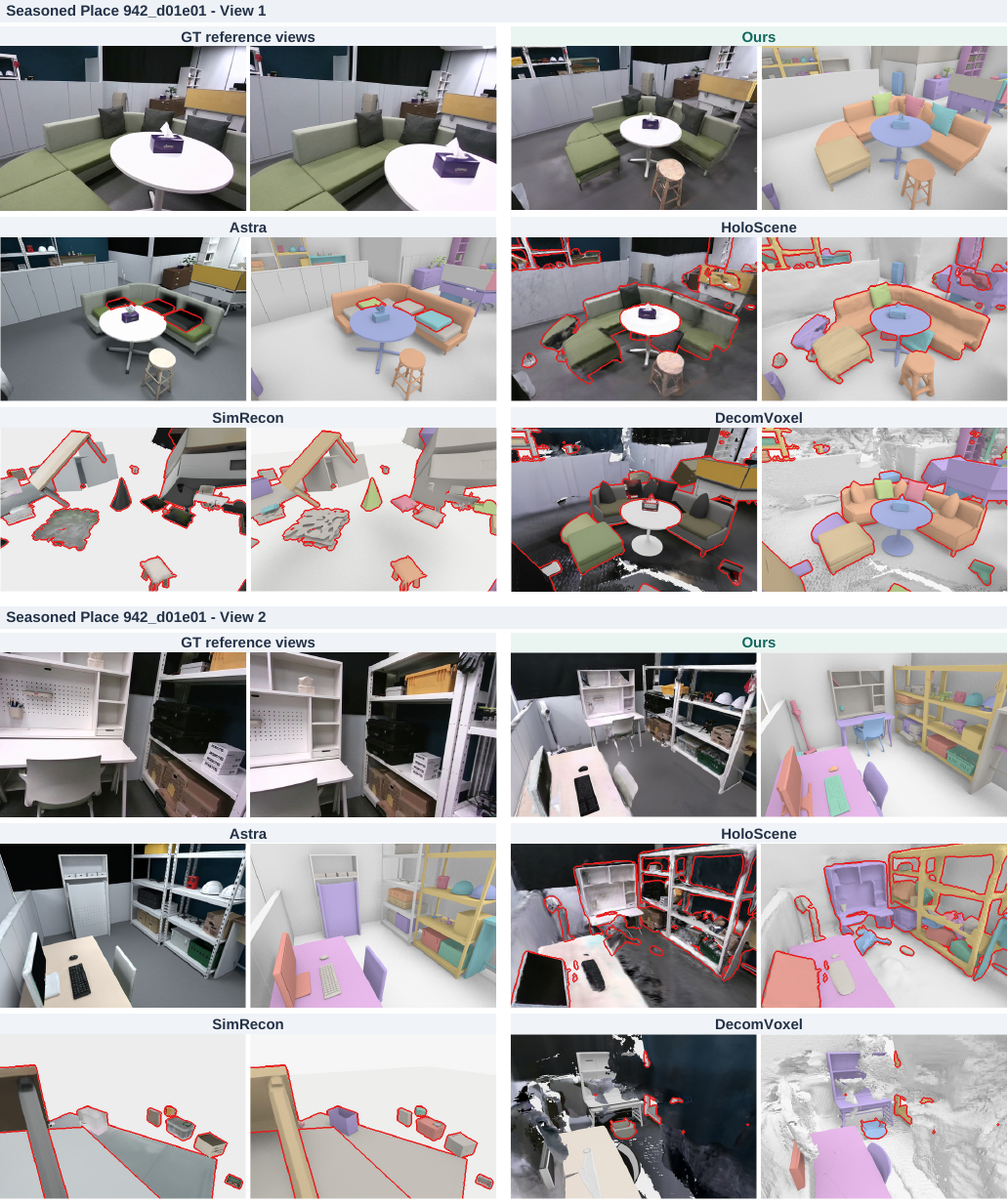}
\caption{\textbf{Scene-level qualitative results on Seasoned Place} (\texttt{942\_d01e01}). The layout and annotations follow Fig.~\ref{fig:supp_scene_multiroom}.}
\label{fig:supp_scene_office_2}
\end{figure*}

\begin{figure*}[p]
\centering
\includegraphics[height=0.9\textheight,width=\linewidth,keepaspectratio]{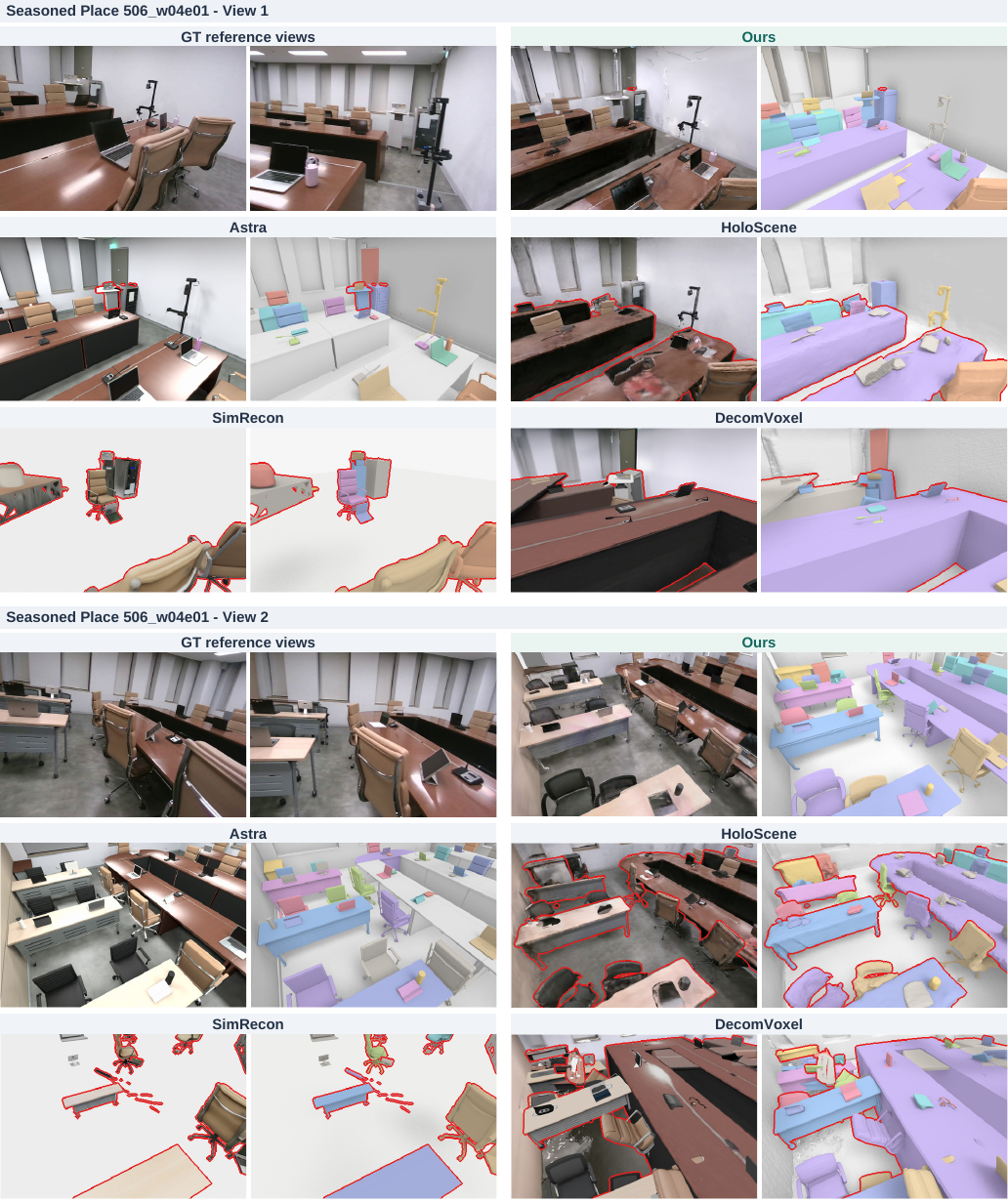}
\caption{\textbf{Scene-level qualitative results on Seasoned Place} (\texttt{506\_w04e01}). The layout and annotations follow Fig.~\ref{fig:supp_scene_multiroom}.}
\label{fig:supp_scene_office_3}
\end{figure*}

\begin{figure*}[p]
\centering
\includegraphics[height=0.9\textheight,width=\linewidth,keepaspectratio]{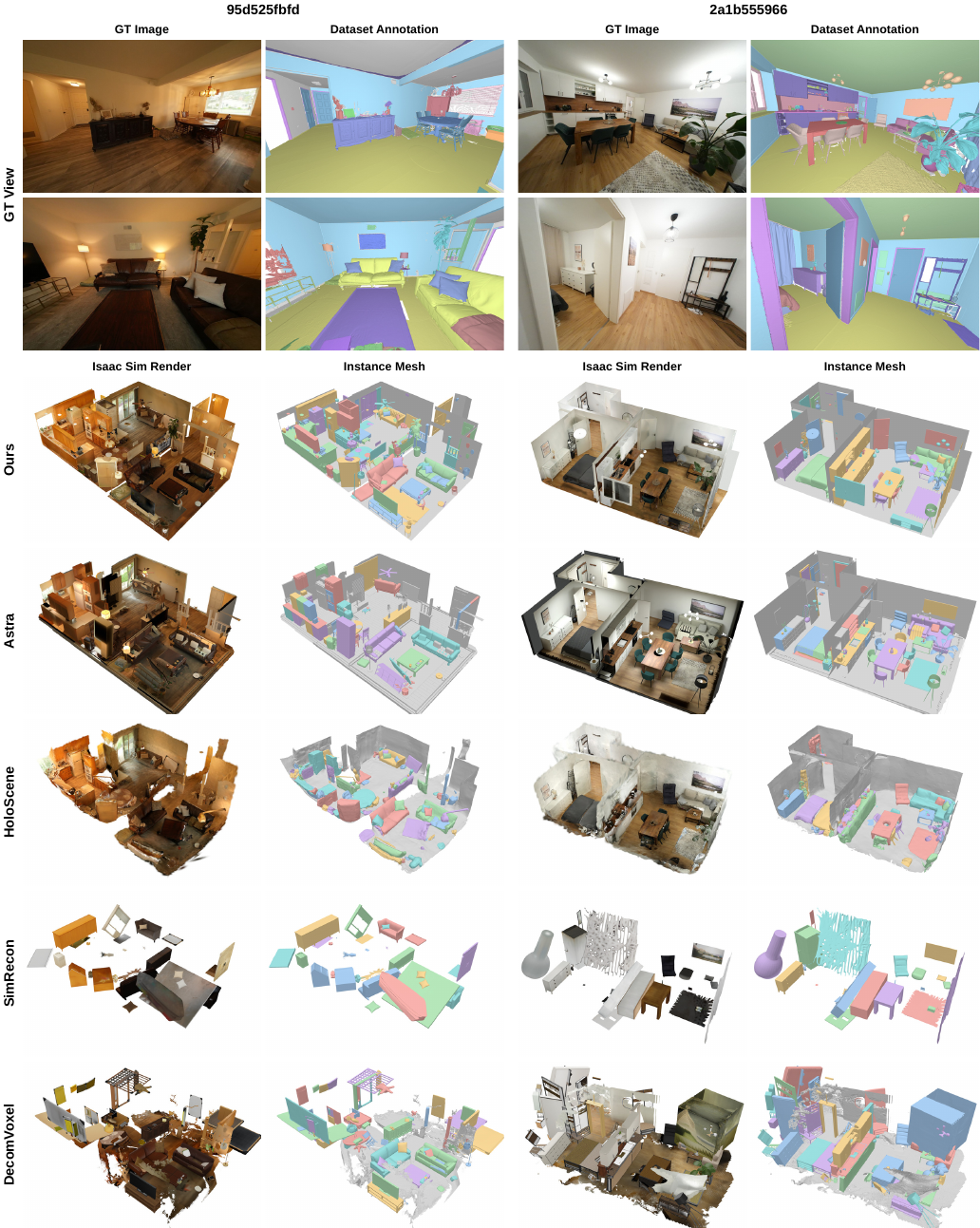}
\caption{\textbf{Full-scene results on ScanNet++} (\texttt{95d525fbfd} and \texttt{2a1b555966}). Each row shows one method, and each scene is viewed from above after the 10\,s simulation, with the walls and ceiling facing the camera removed. For each scene, the left column shows the Isaac Sim render, and the right column shows the instance meshes, one color per object and the background in gray.}
\label{fig:supp_fullscene_1}
\end{figure*}

\begin{figure*}[p]
\centering
\includegraphics[height=0.9\textheight,width=\linewidth,keepaspectratio]{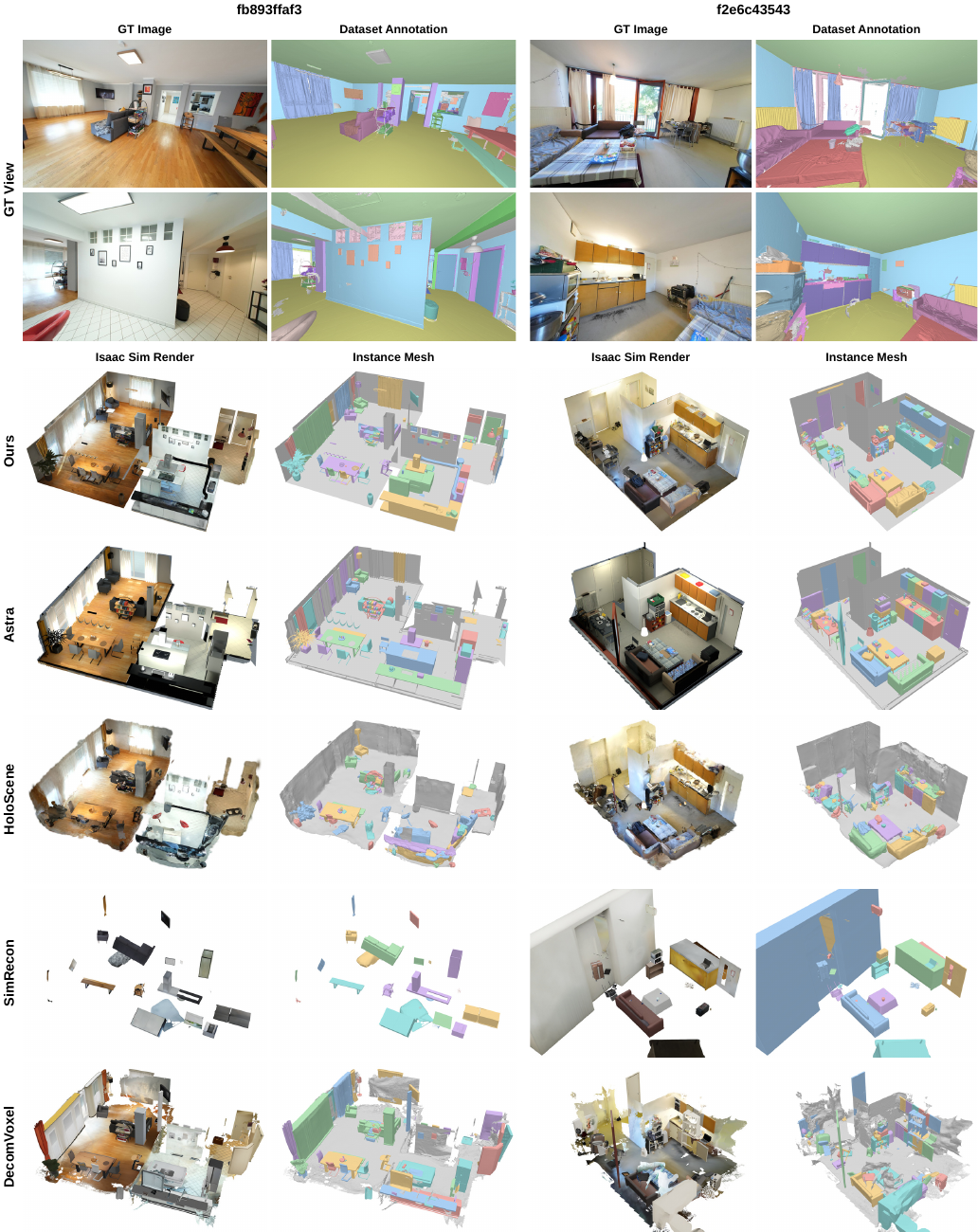}
\caption{\textbf{Full-scene results on ScanNet++} (\texttt{fb893ffaf3} and \texttt{f2e6c43543}). The layout follows Fig.~\ref{fig:supp_fullscene_1}.}
\label{fig:supp_fullscene_2}
\end{figure*}

\begin{figure*}[p]
\centering
\includegraphics[height=0.9\textheight,width=\linewidth,keepaspectratio]{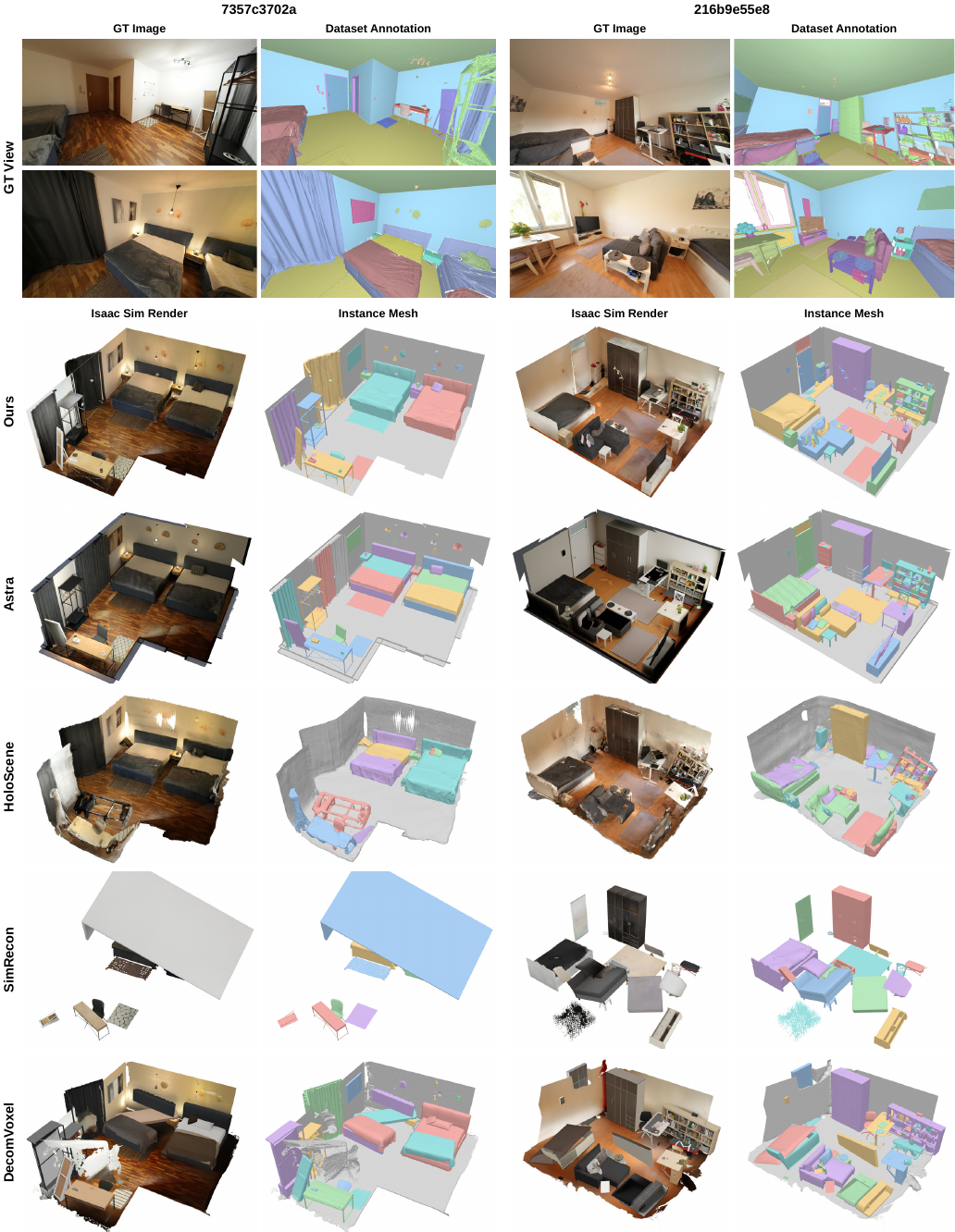}
\caption{\textbf{Full-scene results on ScanNet++} (\texttt{7357c3702a} and \texttt{216b9e55e8}). The layout follows Fig.~\ref{fig:supp_fullscene_1}.}
\label{fig:supp_fullscene_3}
\end{figure*}

\begin{figure*}[p]
\centering
\includegraphics[height=0.9\textheight,width=\linewidth,keepaspectratio]{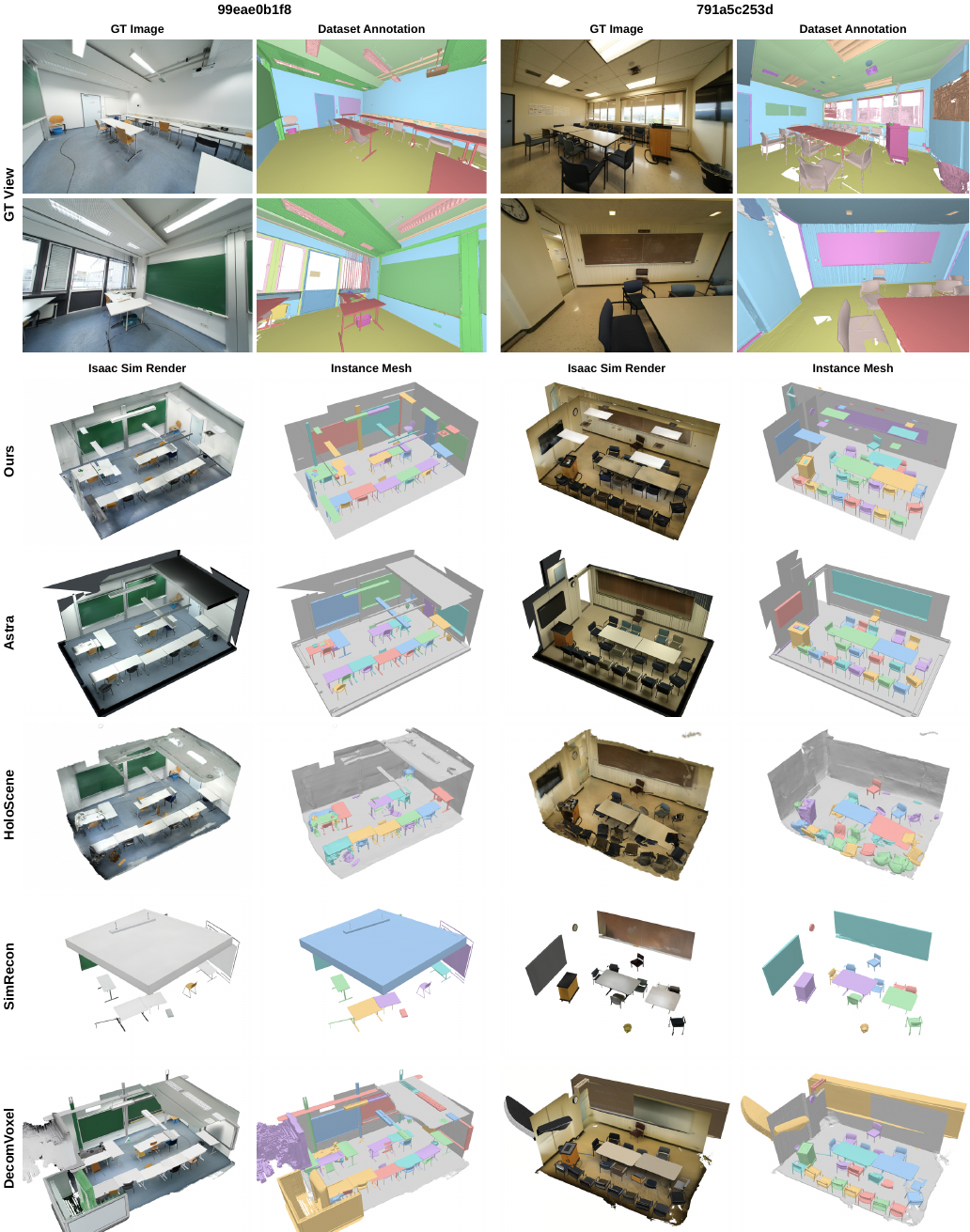}
\caption{\textbf{Full-scene results on ScanNet++} (\texttt{99eae0b1f8} and \texttt{791a5c253d}). The layout follows Fig.~\ref{fig:supp_fullscene_1}.}
\label{fig:supp_fullscene_4}
\end{figure*}

\begin{figure*}[p]
\centering
\includegraphics[height=0.9\textheight,width=\linewidth,keepaspectratio]{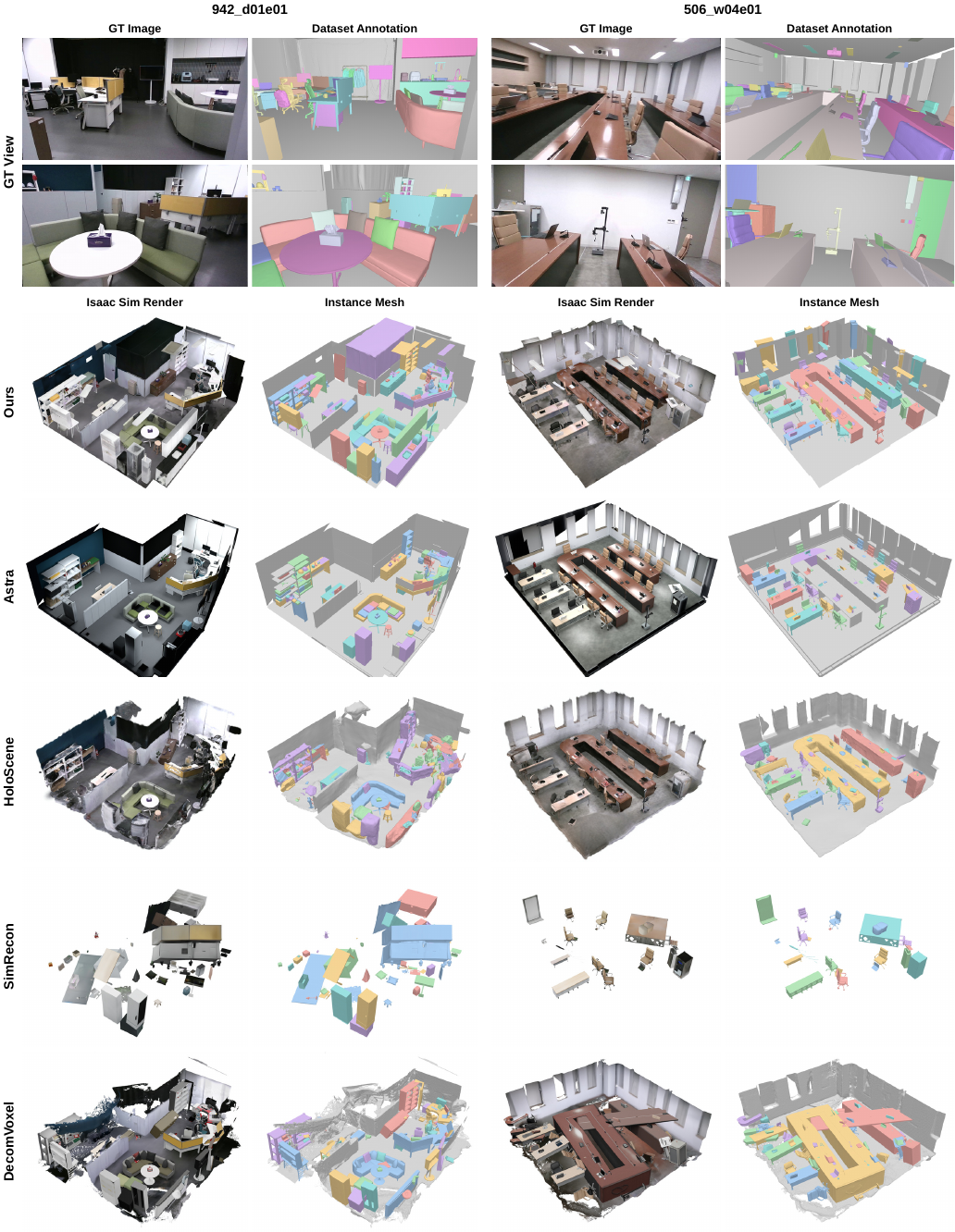}
\caption{\textbf{Full-scene results on Seasoned Place} (\texttt{942\_d01e01} and \texttt{506\_w04e01}). The layout follows Fig.~\ref{fig:supp_fullscene_1}.}
\label{fig:supp_fullscene_5}
\end{figure*}

Figs.~\ref{fig:supp_scene_multiroom}--\ref{fig:supp_scene_office_3} compare the reconstructed scenes of all methods across the ten scenes. Each figure contains two scene views, each accompanied by two nearby captured reference images. Each method is shown after the 10\,s simulation with its rendered appearance (left) and its meshes colored by instance (right). Red outlines mark objects that move by more than 5\,cm or $5^\circ$ during the simulation. Figs.~\ref{fig:supp_fullscene_1}--\ref{fig:supp_fullscene_5} show each whole scene from above after the simulation, with the walls and ceiling facing the camera removed.

\subsection{Instance-level Qualitative Results}
\label{sec:supp_instance_results}
\begin{figure*}[p]
\centering
\begin{subfigure}{0.95\linewidth}
  \centering
  \caption{Chair (ScanNet++)}
  \includegraphics[width=\linewidth]{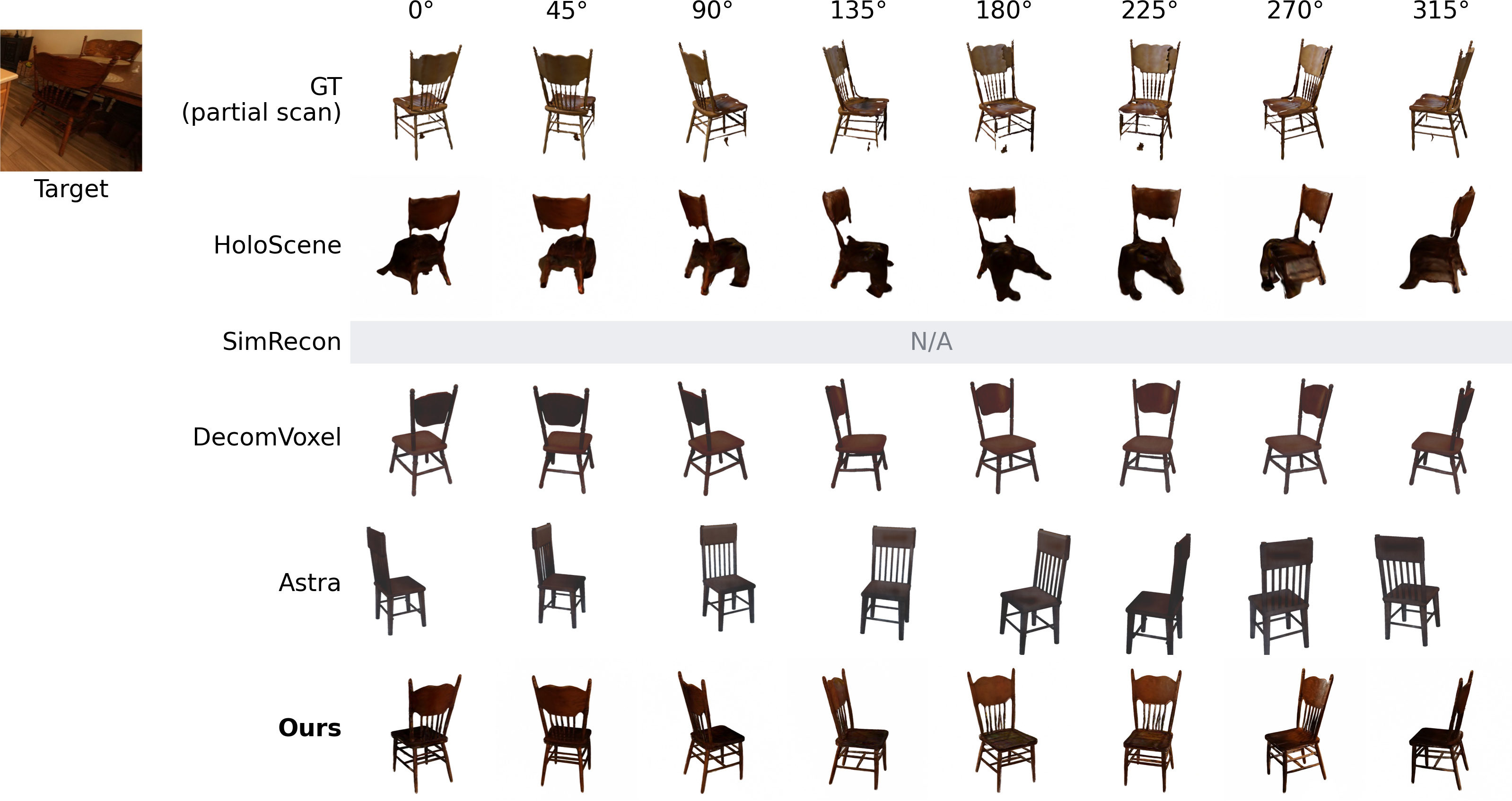}
\end{subfigure}
\vspace{12pt}

\begin{subfigure}{0.95\linewidth}
  \centering
  \caption{Laundry basket (ScanNet++)}
  \includegraphics[width=\linewidth]{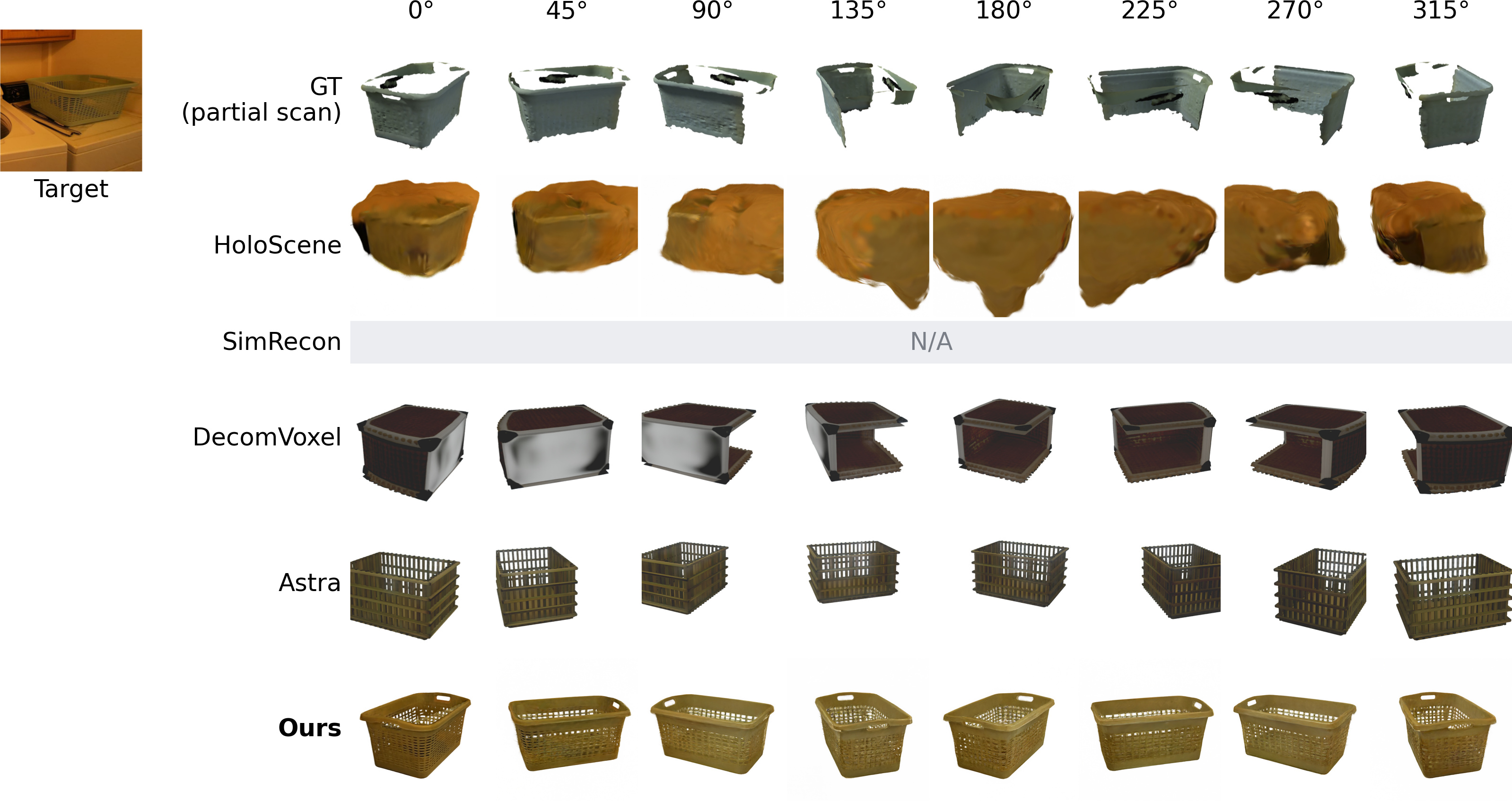}
\end{subfigure}
\caption{\textbf{Instance-level qualitative results on ScanNet++.} Each object is rendered at eight azimuths, and the ground truth is the partial scan. N/A indicates that the method does not reconstruct the object as a separate instance.}
\label{fig:supp_qual_scannet1}
\end{figure*}

\begin{figure*}[p]
\centering
\begin{subfigure}{0.95\linewidth}
  \centering
  \caption{Projector (ScanNet++)}
  \includegraphics[width=\linewidth]{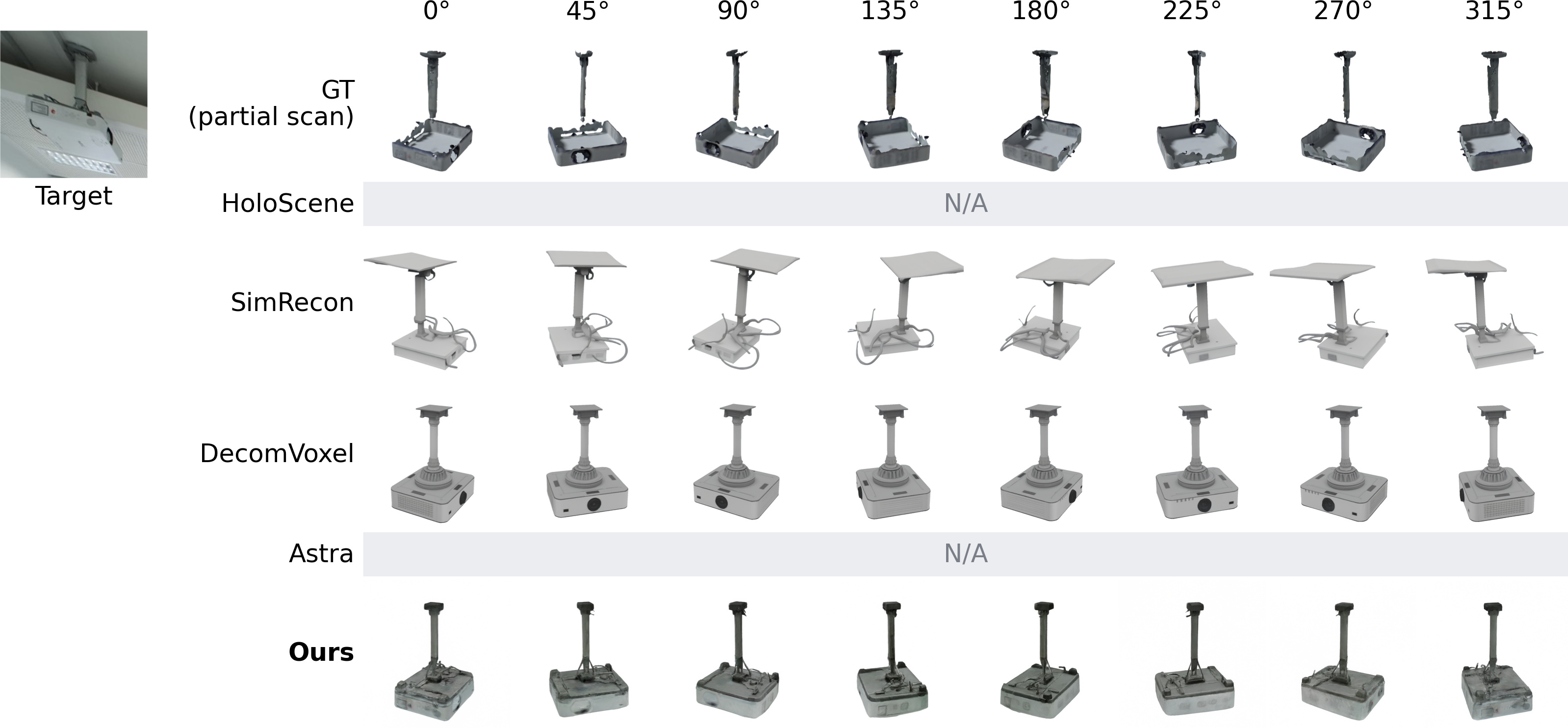}
\end{subfigure}
\vspace{12pt}

\begin{subfigure}{0.95\linewidth}
  \centering
  \caption{Stand mixer (ScanNet++)}
  \includegraphics[width=\linewidth]{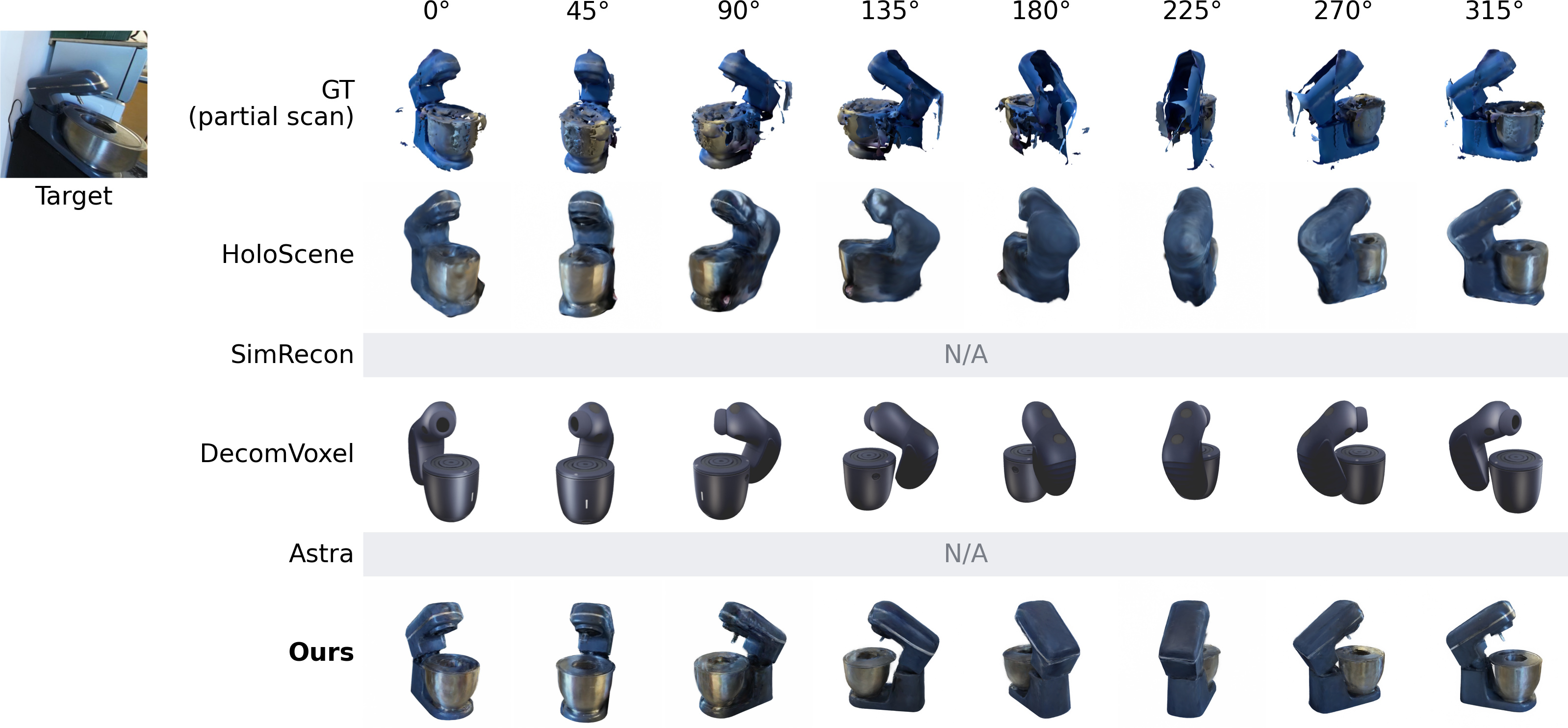}
\end{subfigure}
\caption{Instance-level qualitative results on ScanNet++ (continued).}
\label{fig:supp_qual_scannet2}
\end{figure*}

\begin{figure*}[p]
\centering
\begin{subfigure}{0.95\linewidth}
  \centering
  \caption{Portable stove (Seasoned Place)}
  \includegraphics[width=\linewidth]{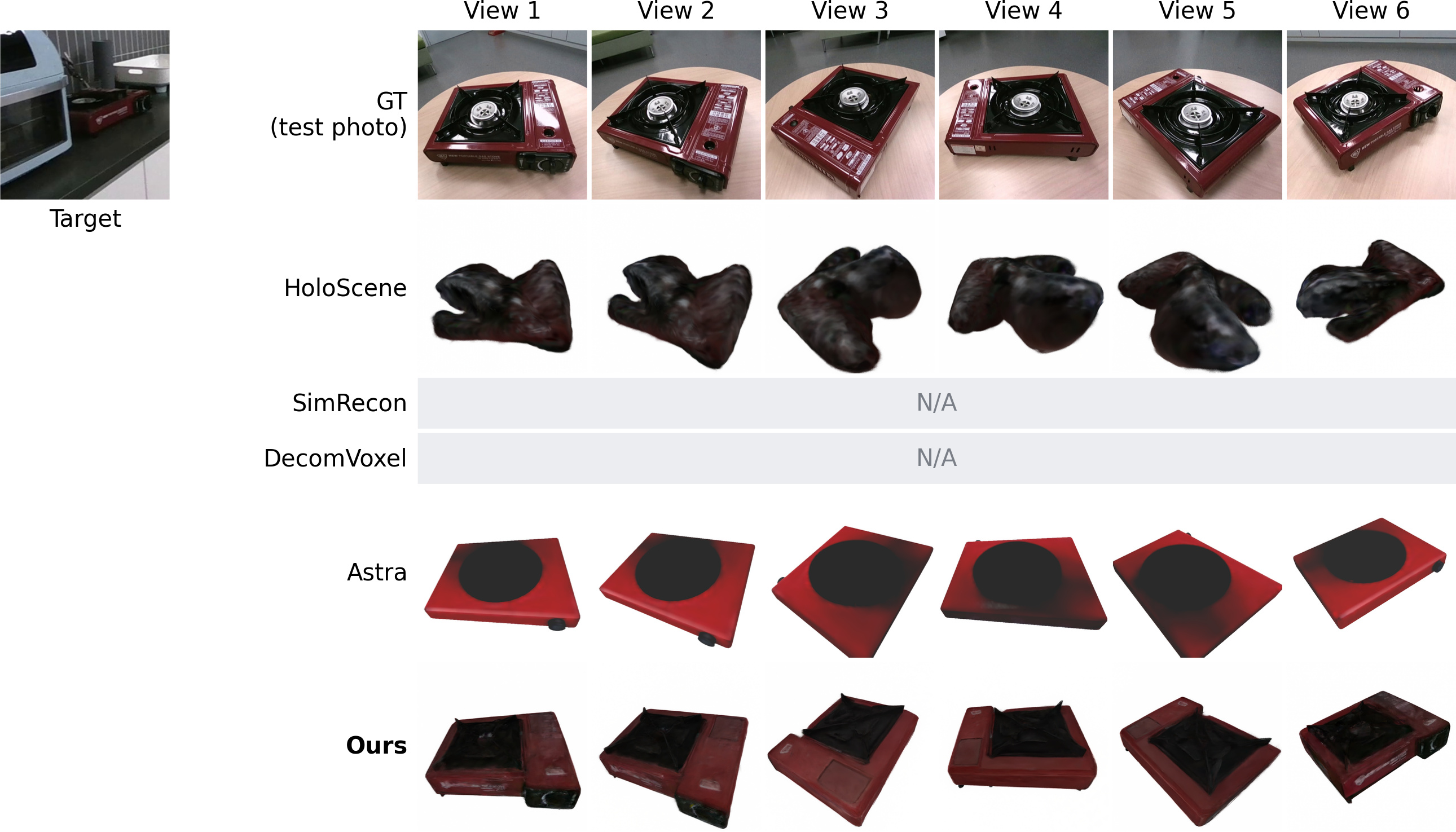}
\end{subfigure}
\vspace{12pt}

\begin{subfigure}{0.95\linewidth}
  \centering
  \caption{Drone controller (Seasoned Place)}
  \includegraphics[width=\linewidth]{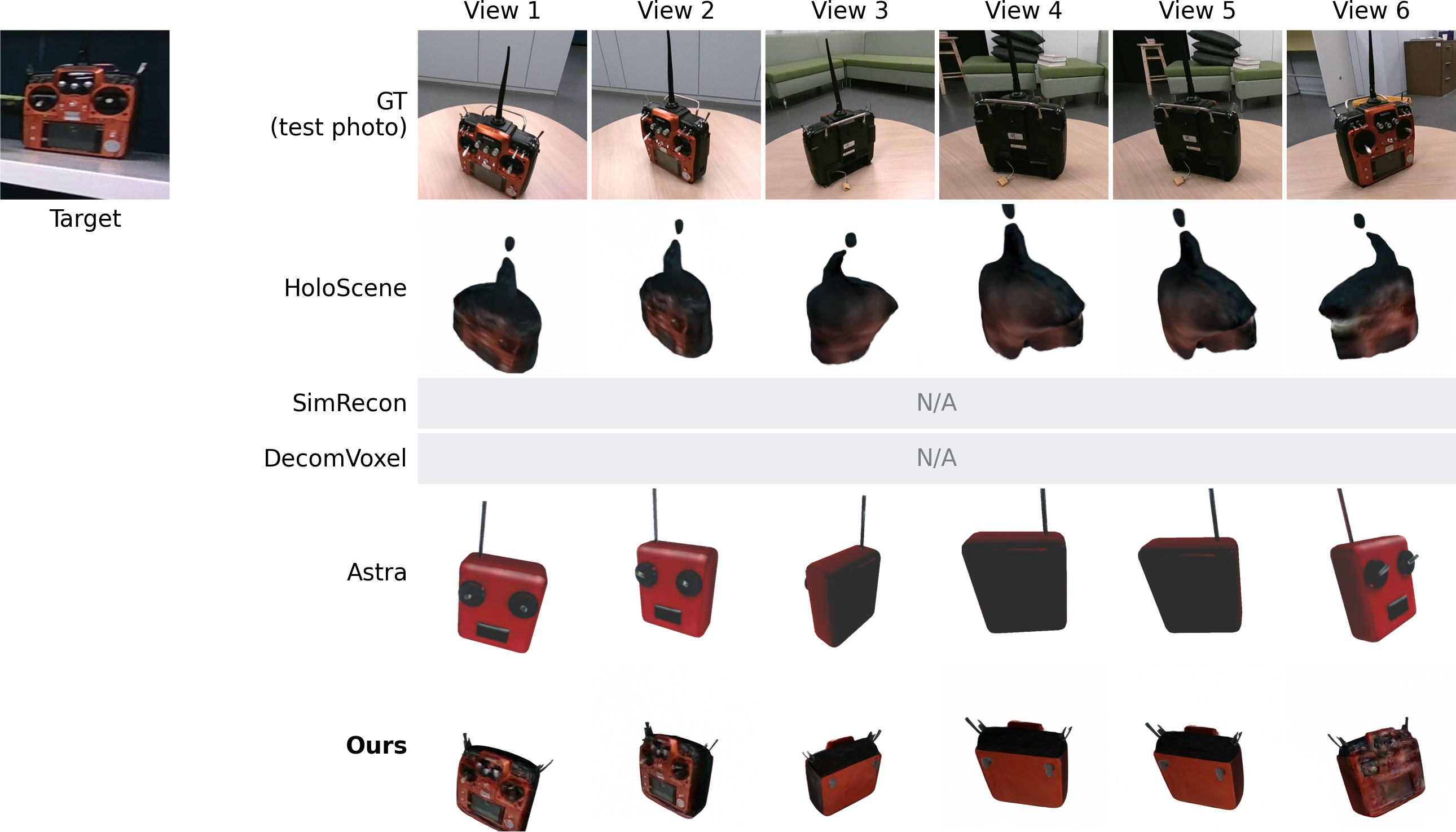}
\end{subfigure}
\caption{\textbf{Instance-level qualitative results on Seasoned Place.} Each object is rendered from the cameras of the test images taken all around it, shown in the first row.}
\label{fig:supp_qual_seasoned}
\end{figure*}

Figs.~\ref{fig:supp_qual_scannet1}--\ref{fig:supp_qual_seasoned} compare the reconstructed objects of each method. For ScanNet++, each object is rendered at eight azimuths around it, and the ground truth is the partial scan, which lacks unobserved surfaces. For Seasoned Place, each object is rendered from the cameras of the test images taken all around it. N/A indicates that the method does not reconstruct the object as a separate instance.

\begin{figure*}[p]
\centering
\includegraphics[width=\linewidth,height=0.88\textheight,keepaspectratio]{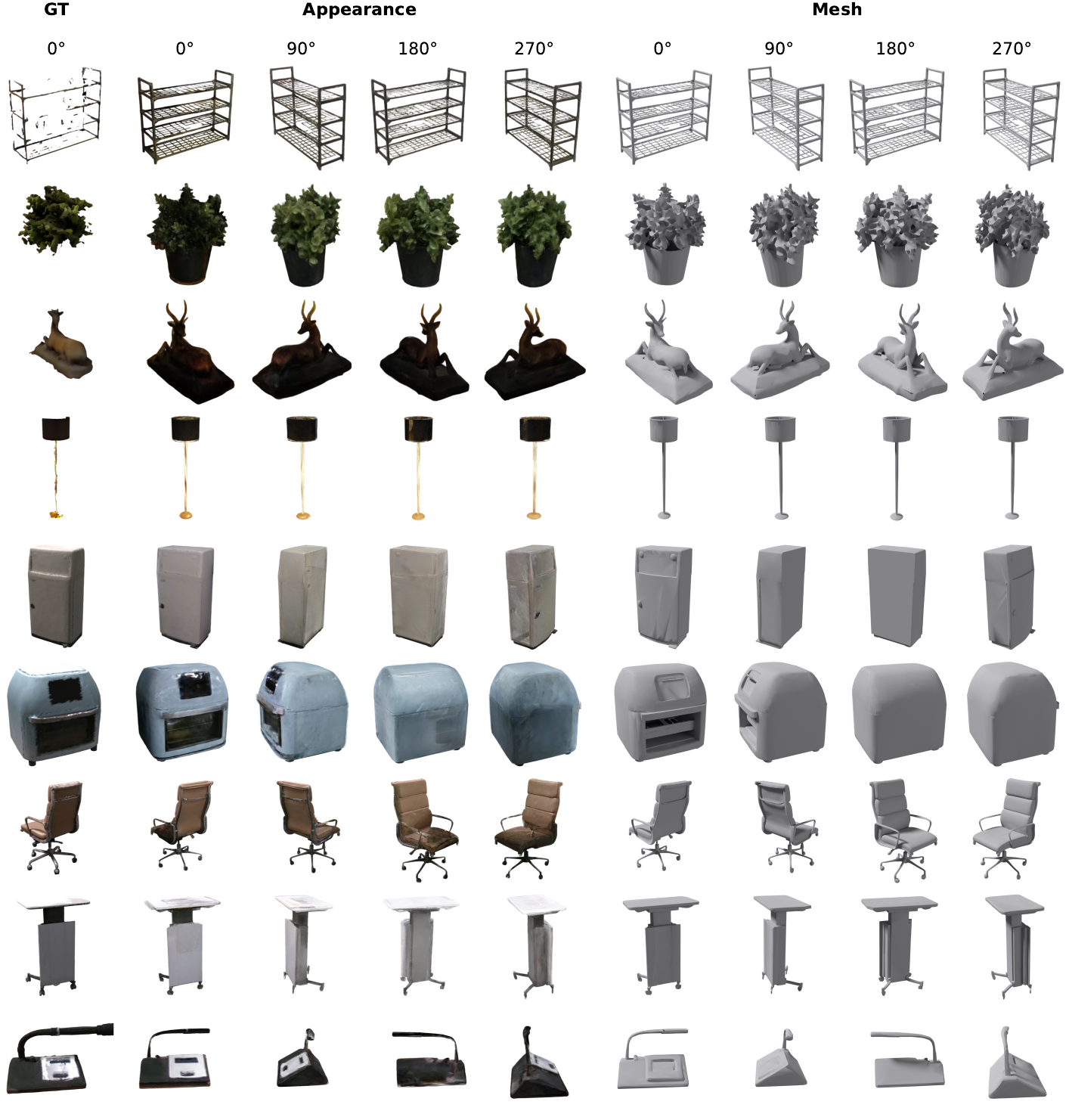}
\caption{\textbf{Additional results of our method.} For each object, the first column shows the ground-truth partial scan, followed by renderings of our textured object (Appearance) and its untextured mesh (Mesh) at four azimuths.}
\label{fig:supp_ours_more}
\end{figure*}

Fig.~\ref{fig:supp_ours_more} shows additional objects reconstructed by our method, with their textured appearance and their geometry from four azimuths.

\begin{figure*}[p]
\centering
\includegraphics[width=\linewidth,height=0.9\textheight,keepaspectratio]{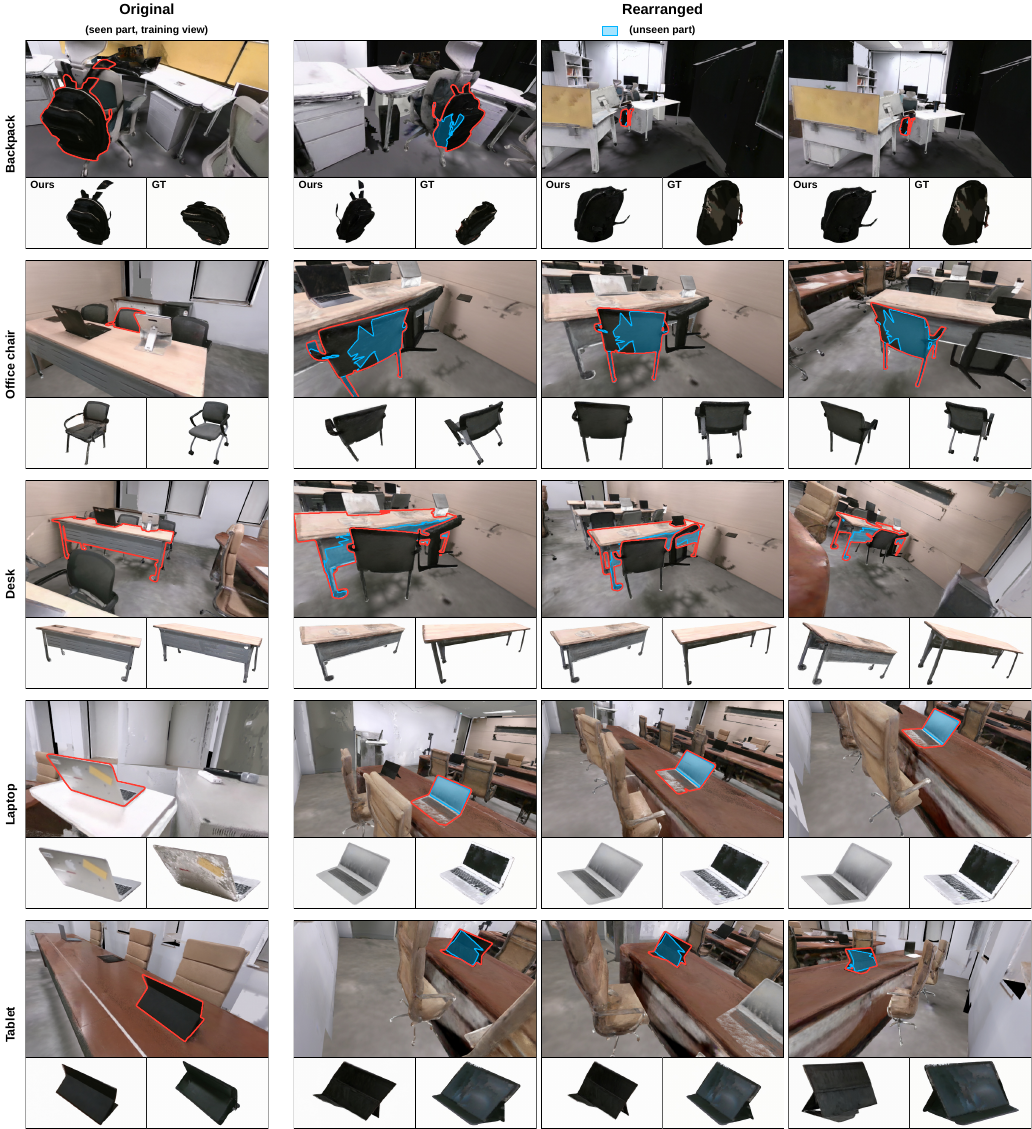}
\caption{\textbf{Additional rearrangement results on Seasoned Place.} Following Fig.~\ref{fig:completion}, five more objects are shown. Each object (red outline) is shown at its original pose in a training view (first column), where mostly its seen part is visible, and at three later tracked poses in the rearranged scenes (other columns), where its unseen part, shaded in blue, is revealed. Below each view, our reconstructed object (Ours) and the ground-truth scan (GT) are rendered alone from the same camera.}
\label{fig:supp_rearrange}
\end{figure*}

Fig.~\ref{fig:supp_rearrange} shows additional rearrangement results on Seasoned Place.
Each object is shown at its original pose and at three later poses that reveal its unseen surfaces.
Below each view, our object and the ground-truth scan are rendered from the same camera.

\captionsetup[subfigure]{position=top, skip=4pt, font=normalsize}

\end{document}